\documentclass[10pt,twocolumn,letterpaper]{article}

\usepackage{arxiv_style}

\definecolor{linkblue}{rgb}{0.21,0.49,0.74}
\usepackage[pagebackref,breaklinks,colorlinks,allcolors=linkblue]{hyperref}

\title{Articulating Static Splats: Skill-Evolving Agents for Parameterized 3DGS via Replay-based Policy Improvement}

\author{
Ruoyu Wu$^{1}$ \quad
Beier Wang$^{1}$ \quad
Zhongju Wang$^{1}$ \quad
Junyan Wang$^{2}$\\
Yawen Chen$^{1}$ \quad
Anton van den Hengel$^{2}$ \quad
Huadong Mo$^{1}$\thanks{\raggedright Correspondence to \href{mailto:huadong.mo@unsw.edu.au}{\mbox{huadong.mo@unsw.edu.au}} and \href{mailto:zhenhong.sun@anu.edu.au}{\mbox{zhenhong.sun@anu.edu.au}}} \quad
Zhenhong Sun$^{3}$\footnotemark[1]\\[0.3em]
{\normalsize $^{1}$University of New South Wales \quad $^{2}$Australian Institute for Machine Learning (AIML), Adelaide University}\\
{\normalsize $^{3}$Australian National University}
}
\makeatletter
\newcommand{\suppopening}{%
  \clearpage
  \twocolumn[\centering\Large\textbf{Appendix}\\\vspace{1.0em}]%
  \setcounter{figure}{0}\setcounter{table}{0}\setcounter{equation}{0}%
  \renewcommand{\thefigure}{S\arabic{figure}}%
  \renewcommand{\thetable}{S\arabic{table}}%
  \renewcommand{\theequation}{S\arabic{equation}}%
  \renewcommand{\theHfigure}{S\arabic{figure}}%
  \renewcommand{\theHtable}{S\arabic{table}}%
  \renewcommand{\theHequation}{S\arabic{equation}}%
  \setlength{\@fptop}{0pt}\setlength{\@dblfptop}{0pt}%
  \setlength{\textfloatsep}{12pt plus 2pt minus 2pt}%
  \setlength{\dbltextfloatsep}{12pt plus 2pt minus 2pt}%
}
\makeatother

\newcommand{\projectpageline}{\par\noindent{\upshape\textbf{Project page:} \href{https://engineeringai-lab.github.io/arise-gs/}{engineeringai-lab.github.io/arise-gs}}}

\begin{document}

\makeatletter
\twocolumn[{%
    \renewcommand{\thefootnote}{\fnsymbol{footnote}}%
    \@maketitle

    \vspace{-2.3em}
    \begin{center}
        \centering
        \captionsetup{type=figure}
        \includegraphics[
            width=\textwidth,
            height=150pt,
            keepaspectratio
        ]{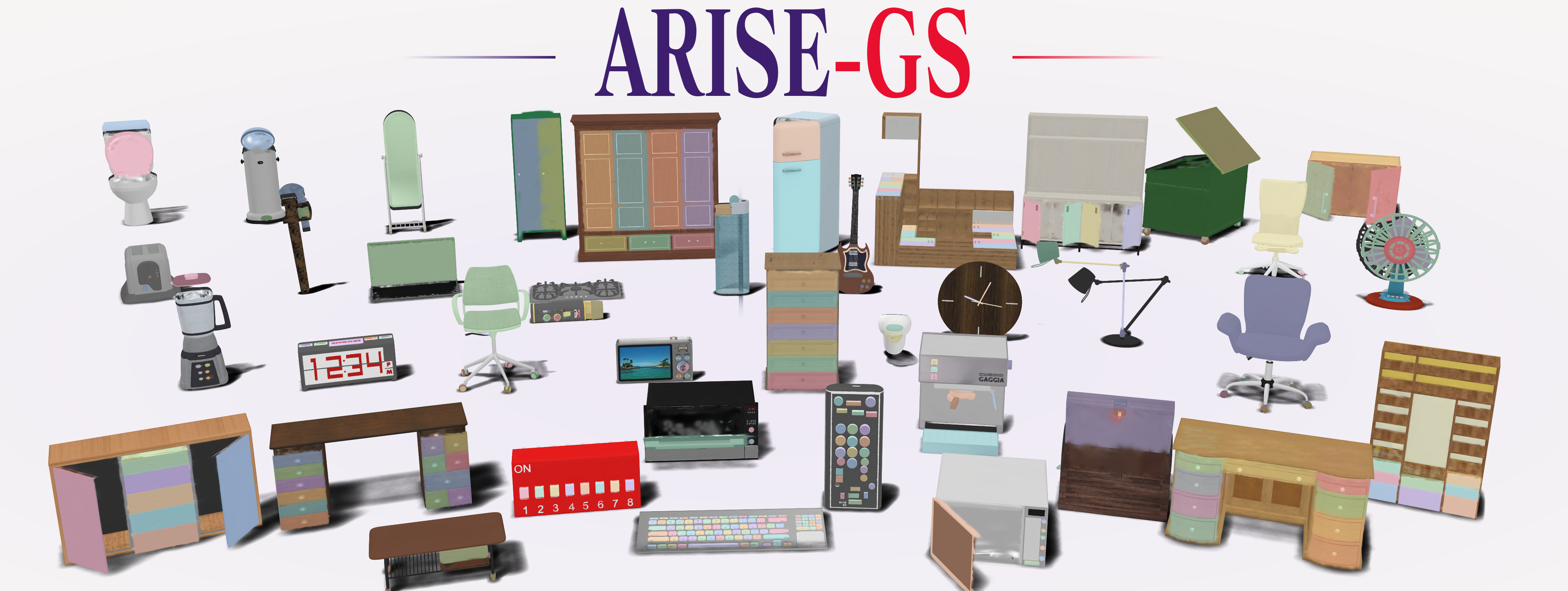}
        \vspace{-0.5em}
        \captionof{figure}{
            \textbf{From Static Splats to Interactive Parameterized 3DGS}.
            ARISE-GS transforms a single static 3DGS into a controllable
            Part–Joint–Motion Gaussian Representation, preserving the
            original Gaussian primitives. By combining native-3D structural
            feedback with skill evolution and learned selection, it turns
            execution experience into transferable articulation capabilities.
        }
        \label{fig:teaser}
    \end{center}%
    \vspace{0.5em}
}]

\begingroup
    \renewcommand{\thefootnote}{\fnsymbol{footnote}}
    \@thanks
\endgroup

\setcounter{footnote}{0}
\global\let\@thanks\@empty
\makeatother

\begin{abstract}
Articulating a static 3D Gaussian Splatting (3DGS) asset enables controllable interaction with visual reconstructions, supporting interactive digital twins and virtual environments.
LLM agents offer a promising route by combining semantic priors of object functionality with programmatic execution.
However, plausible reasoning can yield structurally inconsistent edits, and repeated trial and error does not automatically become reusable construction expertise.
Skills can turn successful repairs into reusable expertise, but their transferability across objects must be validated. Effective skill selection also requires considering the current structural state and expected recovery benefit.
We introduce \textbf{ARISE-GS}
(\textbf{A}rticulation via \textbf{R}eplay-based policy \textbf{I}mprovement and \textbf{S}kill \textbf{E}volution for \textbf{G}aussian \textbf{S}platting),
skill-evolving agents that transform static Gaussian assets into \emph{Parameterized 3DGS} of a Part-Joint-Motion Gaussian representation.
\emph{Evaluator-Guided Gaussian Parameterization} combines a \emph{Native-3D Structural Evaluator} with \emph{Skill-Augmented LLM Agents}, grounding flexible execution in explicit asset structure and actionable three-dimensional feedback.
\emph{Replay-Validated Skill Evolution} converts local repair experience into validated, reusable procedures, supporting capability accumulation across objects.
\emph{Description-Conditioned DQN Curator} learns context-dependent skill values through replay-based policy improvement, directing skill use according to expected recovery benefit and execution cost.
Experiments demonstrate improved articulation recovery and reduced execution costs with parameterized 3DGS representation.
\ifdefined\projectpageline\projectpageline\fi
\end{abstract}

\section{Introduction}
\label{sec:introduction}

Articulating static 3D Gaussian Splatting (3DGS) assets aims to transform appearance-rich object representations into controllable digital assets for interactive digital twins, virtual content creation, and embodied environments. A reconstructed cabinet, for example, should support opening its doors and sliding its drawers while retaining its instance-specific geometry and appearance. This requires recovering three interdependent aspects of the object: which Gaussians constitute each part, how these parts are connected by joints, and how joint configurations determine their motion. We refer to this part–joint–motion representation as \textbf{Parameterized 3DGS}. Our goal is to recover this representation directly from an existing static 3DGS, without observing additional articulation states. Such parameterization would reduce manual effort in part decomposition, joint specification, and motion authoring, enabling existing visual reconstructions to support controllable interaction.

Existing methods recover articulated structure using complementary sources of geometric and semantic evidence. ArtGS~\cite{artgs_liu2025} and SplArt~\cite{splart_lin2025} exploit observations across articulation configurations, while SPAGS~\cite{spags_wu2026} incorporates vision-language reasoning to estimate parts and joints from sparse views of a single state.
Articulate-Anything~\cite{articulateanything_le2024} further demonstrates the effectiveness of LLM-driven programmatic construction for articulated mesh assets.
More recently, frontier agentic systems powered by GPT-6 Astra~\cite{astra_gpt6} and Claude Opus~\cite{opus55_claude} have popularized the \emph{LLM+Skill} paradigm, combining adaptive reasoning with reusable executable workflows. However, extending such capabilities to Gaussian assets is challenging, as 3DGS lacks the explicit surfaces and topology that facilitate structural editing and verification in meshes. While skill-augmented LLM agents can still reason over Gaussian geometry and perform structural revisions, plausible edits may conceal incorrect articulations, and successful repairs do not necessarily generalize across objects.
This raises our central question: \textit{How can skill-augmented LLM agents reliably parameterize static Gaussian assets while turning execution experience into reusable skills and increasingly effective construction policies?}

Addressing this question presents three interrelated challenges. First, \emph{structural grounding and consistency}: static Gaussians lack explicit part and joint structures, while visually plausible hypotheses may produce inconsistent motion. Reliable parameterization therefore requires a unified framework to represent, evaluate, and iteratively refine part--joint--motion relationships using native-3D evidence. Second, \emph{skill transferability}: a repair that succeeds on one object may fail elsewhere or undermine previously successful behavior. Reusable skills must therefore be validated beyond their original execution. Third, \emph{adaptive skill selection}: the value of a skill depends not only on the current structural state but also on its downstream impact on recovery quality and execution cost. Effective selection must learn from execution rather than semantic relevance alone.

We present \textbf{ARISE-GS}, a skill-evolving agent framework for constructing Parameterized 3DGS through progressively improved execution. First, \emph{Evaluator-Guided Gaussian Parameterization} integrates an explicit part-joint-motion representation, a \emph{Native-3D Structural Evaluator}, and \emph{Skill-Augmented LLM Agents}, grounding iterative construction in geometric and motion evidence to improve structural consistency. Building on this process, \emph{Replay-Validated Skill Evolution} transforms execution failures and repairs into reusable procedures, validating them through matched-state replay and cross-object evaluation to promote reliable skill transfer. As these capabilities accumulate, \emph{Description-Conditioned DQN Curator} learns context-dependent skill values from execution trajectories and counterfactual outcomes, improving selection based on downstream recovery quality and execution cost. Together, these components establish a feedback-driven cycle that progressively improves structural reliability, reusable capabilities, and execution decisions across objects. During development, the skill library evolves through feedback while the Curator is periodically trained with the library fixed. At inference, both are fixed and operate with native-3D evaluation without requiring ground-truth rewards.

\begin{figure*}[t]
    \centering
    \includegraphics[width=\textwidth]{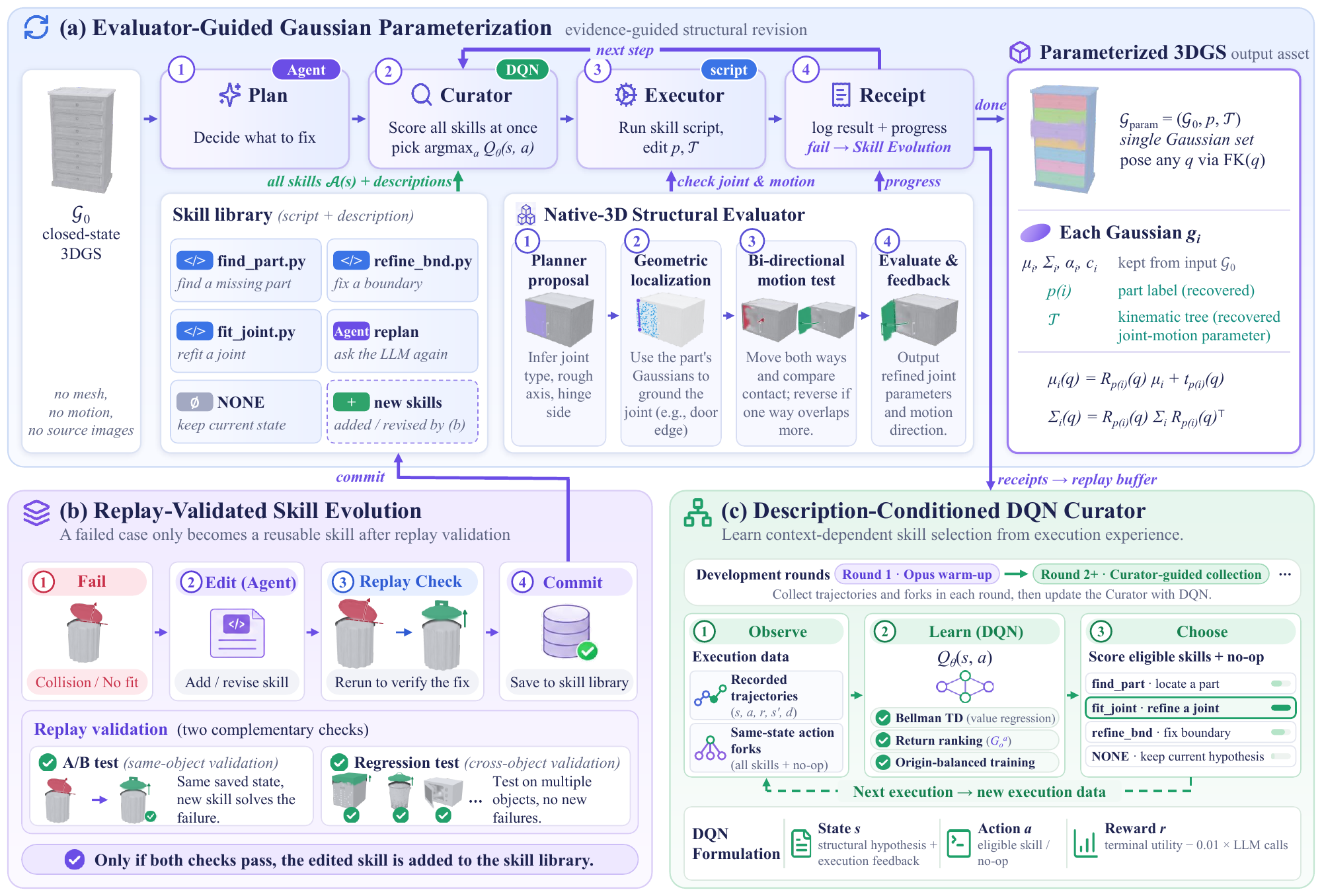}
    \caption{\textbf{Overview of ARISE-GS.}  \textbf{(a) Evaluator-Guided Gaussian Parameterization} uses a Plan--Curator--Executor--Receipt loop to revise part ownership and joint hypotheses using native-3D evidence, yielding Parameterized 3DGS.  Execution records support \textbf{(b) replay-validated skill evolution}, which verifies revised skills through matched replay, and \textbf{(c) description-conditioned DQN Curator}, which learns skill selection from recovery trajectories and same-state forks. The evolved skills and trained Curator are reused across objects.}
    \label{fig:ARISE-GS_pipeline}
\end{figure*}

\section{Related Work}
\label{sec:related_work}

\noindent\textbf{Articulated Structure Recovery.}
Articulated structure recovery seeks to infer movable parts and their kinematic relationships from limited observations. Shape2Motion~\cite{shape2motion_wang2019} jointly predicts movable parts and motion attributes from a shape, while Particulate~\cite{particulate_li2026} predicts articulation from a static mesh in a feed-forward manner. ArtLLM~\cite{artllm_wang2026}, SIMART~\cite{simart_zhang2026}, and Articulate AnyMesh~\cite{ArticulateAnymesh_Qiu2025} incorporate language or multimodal priors into part and joint recovery. GEOPARD~\cite{geopard_goyal2025} searches feasible part motions for pretraining, while Articulate-Anything~\cite{articulateanything_le2024} iteratively revises simulated articulations through feedback.
ARISE-GS directly constructs and iteratively refines articulated structures from a single static 3DGS using native-3D geometric feedback.

\noindent\textbf{Geometry and Motion Reasoning with 3DGS.}
Beyond rendering, 3DGS supports geometric queries and articulated motion reasoning, although existing approaches rely on different observation conditions. Gaussian Opacity Fields~\cite{gof_yu2024} enable geometry queries, while Splat-Nav~\cite{splatnav_chen2025} plans around obstacles represented by Gaussians. ArtGS~\cite{artgs_liu2025}, SplArt~\cite{splart_lin2025}, Part$^{2}$GS~\cite{part2gs_yu2026}, and REArtGS++~\cite{reartgspp_wu2026} exploit observations from different articulation states; Part$^{2}$GS uses contact and collision constraints. FreeArtGS~\cite{freeartgs_dai2026} relies on RGB-D video motion. Recently, SPAGS~\cite{spags_wu2026} reconstructs planar Gaussians from sparse single-state images before estimating per-Gaussian parts, a kinematic tree, and joint parameters.
ARISE-GS instead operates directly on an existing static 3DGS, leveraging native-3D structural feedback to recover and refine articulation without source images or observed motion.

\noindent\textbf{Skill Learning and Self-Evolving Agents.}
Feedback-driven agents can improve both the skills they execute and the policies used to select them. Reflexion~\cite{reflexion_shinn2023} stores verbal feedback, Voyager~\cite{voyager_wang2023} accumulates executable skills, and Skill-3D~\cite{Skill3D_Li2026} revises reusable spatial-reasoning skills. SkillOS~\cite{skillos_ouyang2026_learningskillcuration} learns repository curation, while Skill-V~\cite{skillv_ma2026} verifies versioned revisions through historical replay. For action selection, deep Q-learning~\cite{mnih2015human} estimates long-term action values from replayed experience.
Building on these advances, ARISE-GS combines replay-validated skill evolution with context-dependent policy learning to progressively improve reliability and efficiency.

\section{Method}
\label{sec:method}
\noindent\textbf{Overview.}
ARISE-GS transforms static Gaussian reconstructions into controllable assets through explicit part--joint--motion parameterization. Given a single closed-state 3DGS asset $\mathcal G_0$, we recover its part ownership and kinematic structure while preserving the original Gaussians, without source images, meshes, or observed motion. To address structural ambiguity, \emph{Evaluator-Guided Gaussian Parameterization} enables iterative construction and refinement through native-3D feedback. Building on this process, \emph{Replay-Validated Skill Evolution} converts execution experience into transferable skills, while the \emph{Description-Conditioned DQN Curator} learns their context-dependent selection. Together, these components progressively improve articulation reliability and execution efficiency across objects as shown in Figure~\ref{fig:ARISE-GS_pipeline}.

\subsection{Evaluator-Guided Gaussian Parameterization}
\label{sec:arisegs-parameterization}
Let $\mathcal G_0=\{g_i\}_{i=1}^{N}$, where $g_i=(\boldsymbol\mu_i,\boldsymbol\Sigma_i,\alpha_i,\mathbf c_i)$ specifies Gaussian center, covariance, opacity, and appearance. We define the resulting \emph{Parameterized 3DGS} and its editable structural hypothesis as
\begin{equation}
\mathcal G_{\mathrm{param}}=(\mathcal G_0,p,\mathcal T),
\qquad H=(p,\mathcal T).
\label{eq:arisegs-representation}
\end{equation}
The ownership map $p:\{1,\ldots,N\}\rightarrow\{0,\ldots,K\}$ assigns each Gaussian to exactly one rigid part, where $0$ is the base and $K$ is the number of non-base parts. The kinematic tree $\mathcal T$ specifies parent--child connections and joint parameters, including type, degrees of freedom, axis, pivot, and motion limits. Parts are distinguished by shared motion rather than appearance. Both $p$ and $\mathcal T$ can be revised, including changes in part count, while $\mathcal G_0$ remains fixed. Taking the input closed state as canonical, forward kinematics at joint displacements $\mathbf q$ yields the composed transform $(\mathbf R_k(\mathbf q),\mathbf t_k(\mathbf q))$ of each part $k$:
\begin{equation}
\begin{aligned}
\boldsymbol\mu_i(\mathbf q)
&=\mathbf R_{p(i)}(\mathbf q)\boldsymbol\mu_i
+\mathbf t_{p(i)}(\mathbf q),\\
\boldsymbol\Sigma_i(\mathbf q)
&=\mathbf R_{p(i)}(\mathbf q)\boldsymbol\Sigma_i
\mathbf R_{p(i)}(\mathbf q)^\top.
\end{aligned}
\label{eq:arisegs-forward-kinematics}
\end{equation}
Thus, articulation is controlled by the recovered part--joint structure without replacing the Gaussian primitives.

\noindent\textbf{Native-3D Structural Evaluator.}
The evaluator tests structural hypotheses using static geometry and counterfactual-motion evidence. A sparse voxel table of visible Gaussian centers supports approximate occupancy and inter-part proximity queries, while spatial gaps, color discontinuities, and disconnected groups suggest part boundaries. Contact layout and hinge alignment constrain candidate joint axes and pivots; feasible translation directions indicate prismatic joint axes. Since closed-state geometry may not distinguish plausible motion directions, the evaluator probes candidate revolute and prismatic joints at multiple displacements in both directions. These probes measure newly introduced overlap relative to closed-state contact, hinge-adjacent anchoring, and rotational symmetry for continuous joints. We summarize the diagnostics of the hypothesis $H_t$ at step $t$ as $D_t=\mathcal E(\mathcal G_0,H_t)$, comprising localized measurements, diagnostic flags, and part--joint--motion verdicts. These diagnostics guide revisions to part ownership, joint placement, and motion direction, or prompt further inspection.

\noindent\textbf{Skill-Augmented LLM Agent for Structural Revision.}
ARISE-GS turns these diagnostics into executable edits through a \emph{Plan--Curator--Executor--Receipt} loop, where a Receipt logs each step. Recovery begins with all Gaussians assigned to the base and no movable joints. The LLM Planner uses rendered views and native-3D evidence to propose part--joint hypotheses, revisiting missing parts and uncertain joints during execution. At step $t$, the Curator uses the decision state $s_t$, which summarizes the Planner's objective, current hypothesis $H_t=(p_t,\mathcal T_t)$, its diagnostics $D_t$, previous attempts, and preceding Receipt. The eligible set $\mathcal A(s_t)$ consists of applicable versioned skills from the library and the no-op action $\varnothing$. Each skill specifies its applicability, inputs, operations, and verification conditions. The Curator selects $a_t\in\mathcal A(s_t)$; the Executor then produces a candidate hypothesis for structural evaluation:
\begin{equation}
\begin{aligned}
\widetilde H_{t+1}
&=\operatorname{Exec}(H_t,a_t;\mathcal G_0,s_t),\\
\widetilde D_{t+1}
&=\mathcal E(\mathcal G_0,\widetilde H_{t+1}).
\end{aligned}
\label{eq:arisegs-execution}
\end{equation}
The agent uses evaluator feedback to retain or undo the candidate, producing $H_{t+1}$. The Receipt $\rho_{t+1}$ records the attempted edit, resulting diagnostics, retention decision, and unresolved issues, informing the next state $s_{t+1}$. For example, an obstructed drawer may require correcting Gaussian ownership rather than reversing its joint direction. No-op leaves $H_t$ unchanged without terminating recovery, although further inspection may update the decision state. Saved hypotheses, execution contexts, and Receipts enable same-state replay during development.

\subsection{Replay-Validated Skill Evolution}
\label{sec:arisegs-evolution}
Structural execution yields object-specific corrections, but a successful local repair does not establish a reusable procedure. Moreover, an unresolved failure may reflect a missing operation, an ineffective skill, or poor skill selection. ARISE-GS therefore diagnoses execution traces to propose procedural changes, and uses matched replay and broader recovery tests to determine whether these changes should enter the skill library.

\noindent\textbf{Failure Diagnosis and Skill Revision.}
During development, an LLM agent examines execution traces, Receipts, and unresolved structural issues. Missing operations motivate new skills, ineffective operations motivate revisions, and applicable but unselected skills may reveal a Curator selection issue. A skill version specifies applicability, inputs, executable operations, and verification conditions; revisions may change any component rather than storing a context lesson. For example, when two adjacent push buttons were merged into one part, we introduced \verb|split_pieces| to separate their Gaussians and assign individual press joints. The skill was added only after replay validation.

\noindent\textbf{Matched Replay and Recovery Validation.}
Each new or revised skill $\sigma'$ is first compared with the incumbent procedure from a saved failure state. The two branches share $\mathcal G_0$, the structural hypothesis $H_t$, the recorded Planner parameters, and the execution context. Both branches run to completion, and we rerun recovery on the triggering objects from the initial closed state; $\operatorname{ABPass}(\sigma')$ holds when the candidate resolves the triggering failure and improves the final articulation in both tests. We then run paired replays on additional development objects; $\operatorname{RegPass}(\sigma')$ holds when they show no measurable regression in joint recovery or part segmentation. A candidate is committed to the library only when it improves recovery without measurable regression in joint recovery or part segmentation: $\operatorname{Commit}(\sigma')=\operatorname{ABPass}(\sigma')\land\operatorname{RegPass}(\sigma')$. Transfer is assessed on objects excluded from version selection. This validation compares procedural versions; the same-state action forks used to train skill selection are defined next.

\subsection{Description-Conditioned DQN Curator}
\label{sec:arisegs-curator}
An evolved skill library provides reusable repairs, but selecting an appropriate skill requires considering the current structural hypothesis. The effect of a selected skill can also extend beyond its immediate execution to later recovery steps. We therefore learn description-conditioned action values from recovery trajectories and controlled same-state action forks, using final structural quality and execution cost to supervise state-dependent skill selection.

\noindent\textbf{Description-Conditioned Action Values.}
Given $s_t$ (Sec.~\ref{sec:arisegs-parameterization}), the Curator scores each eligible skill and no-op in $\mathcal A(s_t)$ using the candidate's description, the current target context, and available native-3D evidence. We first adapt a Qwen3.5-0.8B backbone~\cite{qwen35blog} with LoRA~\cite{LoRA_Hu2021} for skill selection, then freeze the adapted backbone and train an action-value head $Q_\theta$. The backbone provides description-conditioned candidate representations, while $Q_\theta(s,a)$ estimates the expected discounted recovery return following action $a$ in state $s$. At inference, the Curator selects
\begin{equation}
a_t=\arg\max_{a\in\mathcal A(s_t)}Q_\theta(s_t,a).
\label{eq:arisegs-skill-selection}
\end{equation}

\noindent\textbf{Same-State Action Forks.}
A recovery trajectory observes the consequences of the chosen action but offers limited evidence about alternatives at the same state. We therefore restore a saved decision state and execute every eligible skill and no-op from the same Gaussian asset, structural hypothesis, and pre-action context. Each skill receives its required parameters, and every branch follows a common continuation protocol until recovery terminates. These forks provide fork-action and branch-continuation transitions for TD learning, as well as observed returns for comparing actions from the same origin. Unlike matched skill-version replay, they compare alternative action choices rather than revisions of one procedure. We score each completed hypothesis using the development utility:

\begin{equation}
U(H)=I(H)+J(H)-0.1F(H),
\label{eq:arisegs-utility}
\end{equation}
where $I$ is part mIoU including the base, $J$ is the fraction of correctly recovered ground-truth joints, and $F$ counts unmatched predicted movable parts. This annotation-based utility is used only during development, not at inference.

\noindent\textbf{Trajectory Reward and DQN Training.}
We collect transitions $(s_i,a_i,r_i,s'_i,d_i)$ from recovery trajectories, fork actions, and the continuations of their branches, where $s_i$ and $s'_i$ are the decision states before and after action $a_i$, and $d_i$ indicates termination of the overall recovery. The reward combines the terminal articulation quality with the cost of LLM invocations in the transition:
\begin{equation}
r_i=-0.01n_i+d_iU(H_i^{\mathrm{term}}),
\label{eq:arisegs-reward}
\end{equation}
where $n_i$ is the number of LLM calls and $H_i^{\mathrm{term}}$ is the terminal hypothesis of the recovery trajectory containing transition $i$. The utility term contributes only if $d_i=1$; nonterminal transitions receive the invocation penalty. We train the action-value head with the Bellman target
\begin{equation}
y_i=r_i+\gamma(1-d_i)\max_{a'\in\mathcal A(s'_i)}Q_{\bar\theta}(s'_i,a'),
\label{eq:arisegs-curator-targets}
\end{equation}
where $\gamma=0.99$ and $Q_{\bar\theta}$ is the target head. Because each fork continues to termination, it also yields an observed discounted return for action $a$ selected at a shared origin $o$:
\begin{equation}
G_o^a=\sum_{k=0}^{L_o^a-1}\gamma^k r_{o,k}^a,
\label{eq:arisegs-fork-return}
\end{equation}
where $L_o^a$ is the branch length and $r_{o,k}^a$ is its reward at step $k$. We prefer $a$ over $b$ when $G_o^a-G_o^b\geq0.01$. Bellman targets propagate observed rewards across successive decisions, while fork returns compare same-state actions. To prevent heavily forked origins from dominating training, we group transitions by origin $o$ into $\mathcal B(o)$ and normalize the weights $w_{i\mid o}$ within each origin. The Curator objective is
\begin{equation}
\begin{aligned}
\mathcal L_{\mathrm{Curator}}
={}&\mathbb E_o\!\Bigg[\sum_{i\in\mathcal B(o)}w_{i\mid o}
\ell_{\mathrm{SL1}}\bigl(Q_\theta(s_i,a_i)-y_i\bigr)\Bigg]\\
&+\lambda_{\mathrm{cons}}\mathcal L_{\mathrm{cons}}
+\lambda_{\mathrm{rank}}\mathcal L_{\mathrm{rank}}.
\end{aligned}
\label{eq:curator-loss}
\end{equation}
Here $\ell_{\mathrm{SL1}}$ is the smooth-$L_1$ temporal-difference loss, the conservative term $\mathcal L_{\mathrm{cons}}$ discourages overestimating unexecuted actions in states where only the behavior action was measured (excluding protocol-imposed stops), and the ranking term $\mathcal L_{\mathrm{rank}}$ favors higher-return actions within a shared fork origin. Their exact definitions, weights, and optimization details are in Sec.~\ref{sec:supp-curator}. Skill revisions occur during development data collection, whereas Curator updates use the collected trajectories and forks with the skill library fixed for each update. Both the library and the trained Curator are fixed at inference.

\section{Experiments}
\label{sec:exp}

\begin{table*}[t]
    \centering
    \caption{Articulation recovery on ARISE-GS-500 (500 objects, 2{,}401 scored movable parts). ARISE-GS takes a single closed-state 3DGS, while competing methods use ground-truth meshes or rendered views. The Sonnet variant replaces the default Opus Planner with Sonnet. Part mIoU and joint accuracy are averaged over objects; correct joints, well-matched parts, and correct parents are reported as counts. }
    \label{tab:main-results}
    \setlength{\tabcolsep}{3.5pt}
    \small
    \begin{tabular}{llcccccc}
        \toprule
        Method & Input &
        \shortstack{Part\\mIoU $\uparrow$} &
        \shortstack{Joint\\Acc. $\uparrow$} &
        \shortstack{Correct\\Joints $\uparrow$} &
        \shortstack{Parts IoU\\$\geq 0.5$ $\uparrow$} &
        \shortstack{Parent\\OK $\uparrow$} &
        \shortstack{Open\\gIoU $\uparrow$} \\
        \midrule
        \textbf{ARISE-GS}
        & \textbf{3DGS}
        & \textbf{0.627}
        & \textbf{0.564}
        & \textbf{1527}
        & \textbf{1348}
        & \textbf{1791}
        & \textbf{0.470} \\
        \textbf{ARISE-GS} (Sonnet~\cite{sonnet55_claude}) & 3DGS
        & 0.561 & 0.450 & 1145 & 1028 & 1469 & 0.397 \\
        \midrule
        Particulate~\cite{particulate_li2026} & Original mesh
        & 0.508 & 0.392 & 606 & 689 & 1057 & 0.346 \\
        Particulate & Watertight mesh
        & 0.392 & 0.277 & 412 & 429 & 918 & 0.219 \\
        SIMART~\cite{simart_zhang2026} & Original mesh
        & 0.303 & 0.105 & 149 & 248 & 581 & 0.108 \\
        ArtLLM~\cite{artllm_wang2026} & Original mesh
        & 0.274 & 0.119 & 161 & 170 & 534 & 0.068 \\
        FAMOS~\cite{famos_qu2026} & 4 views
        & 0.242 & 0.024 & 25 & 100 & 500 & 0.086 \\
        S2O~\cite{acd_s2ostaticopenableenhancement_iliash2024} & Original mesh
        & 0.257 & 0.045 & 80 & 142 & 266 & 0.129 \\
        URDF-Anything~\cite{urdf_anything_li2026}  & Original mesh
        & 0.182 & 0.027 & 36 & 20 & 585 & -0.022 \\
        ArticulateAnymesh~\cite{ArticulateAnymesh_Qiu2025} & Original mesh
        & 0.383  & 0.152 & 230 & 392 & 637 & 0.182 \\
        \bottomrule
    \end{tabular}
\end{table*}

\begin{figure*}[t]
    \centering
    \includegraphics[width=0.97\textwidth]{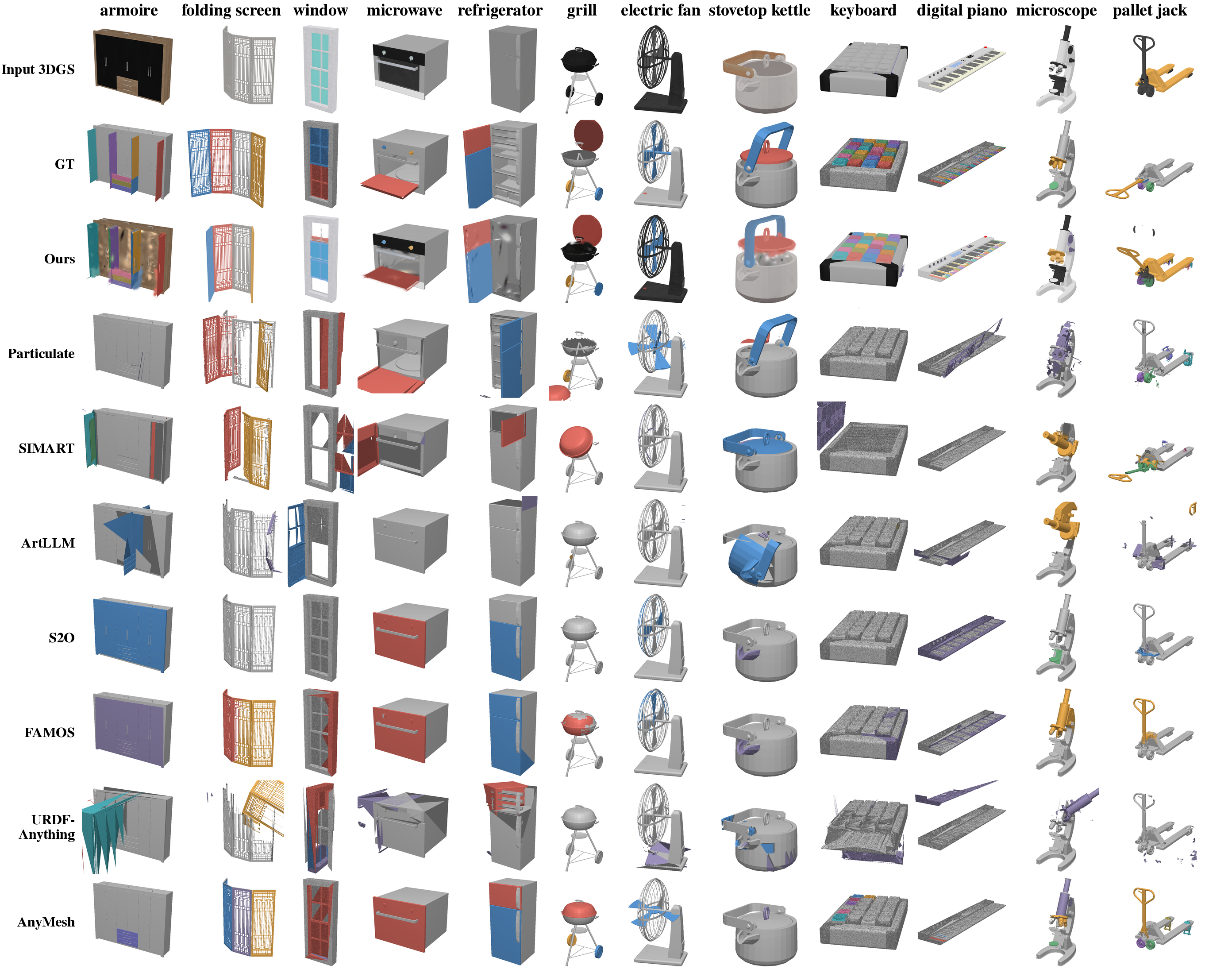}
    \caption{\textbf{Qualitative articulation recovery.} Rows show the closed-state input 3DGS, ground truth, and articulated outputs from ARISE-GS and    competing methods. Colors identify movable parts and reveal recovered     motion and part boundaries. Methods are visualized in their native
    output representations.}
    \label{fig:qualitive1}
\end{figure*}

\subsection{Implementation Details}
\noindent\textbf{ARISE-GS-500 Benchmark.}
Existing articulation benchmarks can exhibit uneven category coverage: storage furniture accounts for 71.4\% of a 77-object PartNet-Mobility~\cite{PartNet_Mobility_SAPIENAS_Xiang2020} test split, while 31 of 88 categories in the Artiverse~\cite{artiverse_iliash2026} test split contain only one object. To evaluate recovery across more diverse structures, we construct ARISE-GS-500 from PartNet-Mobility~\cite{PartNet_Mobility_SAPIENAS_Xiang2020}, ArtVIP~\cite{ArtVIPAD_Jin2025}, ACD~\cite{acd_s2ostaticopenableenhancement_iliash2024}, and Artiverse~\cite{artiverse_iliash2026}. The benchmark contains 500 objects from 108 merged categories, with at most six objects per category, including 450 multi-joint objects. Each instance provides a closed-state asset for inference and ground-truth part assignments and a kinematic tree for evaluation. Joints whose child parts are unobservable in the closed state are excluded from scoring. Further dataset statistics and construction details are provided in Sec.~\ref{sec:supp-benchmark}.

\noindent\textbf{Evaluation protocol.}
We assess part decomposition, joint correctness, and articulated geometry. ARISE-GS uses only the static 3DGS; mesh-based baselines use original ground-truth meshes (or the indicated watertight variant), while FAMOS uses multi-views. We evaluate publicly available baselines in their native output representations. Part mIoU and joint accuracy are object-averaged; correct joints, parents, and parts with IoU $\geq0.5$ are aggregate counts. A joint is correct when its type, degrees of freedom, axis (within $10^\circ$), applicable pivot and opening direction agree with ground truth. We report open bbox gIoU following Particulate~\cite{particulate_li2026}, using open states only for evaluation.

\noindent\textbf{Development Protocol.}
Development objects are drawn from the same source datasets as ARISE-GS-500, excluding its evaluation objects. Each 3DGS asset is reconstructed from multi-view renders of its closed-state mesh; only the 3DGS is provided at inference. Development uses five rounds of 400 new objects each. Opus selects skills during warm-up, followed by Curator-guided collection. Skills evolve during collection, and the DQN is updated after each round from recorded trajectories and same-state forks. The library and Curator are then fixed, so ARISE-GS-500 results measure reusable recovery on unseen objects.

\begin{table}[t]
    \centering
    \caption{Articulation recovery and efficiency on a 100-object ARISE-GS-500 subset (517 joints), averaged per object. Free-form Opus uses no skills; Opus-ruled skill runs the Round 5 library in a fixed Opus-written order, ARISE-GS via the DQN Curator.}
    \label{tab:efficiency}
    \setlength{\tabcolsep}{2.5pt}
    \footnotesize
    \begin{tabular}{lccccc}
        \toprule
        Method &
        \shortstack{Part\\mIoU $\uparrow$} &
        \shortstack{Joint\\Acc. $\uparrow$} &
        \shortstack{LLM Calls\\$\downarrow$} &
        \shortstack{Cost (\$)\\$\downarrow$} &
        \shortstack{Time (s)\\$\downarrow$} \\
        \midrule
        Free-form Opus
        & 0.446 & 0.357 & 9.5 & 0.243 & 76.4 \\
        Opus-ruled skill & 0.592 & 0.520 & 2.0 & 0.118 & 35.5 \\
        \textbf{ARISE-GS}
        & \textbf{0.636}
        & \textbf{0.591}
        & \textbf{2.0}
        & \textbf{0.115}
        & \textbf{31.4} \\
        \bottomrule
    \end{tabular}
\end{table}

\subsection{Main Results}
\paragraph{Quantitative Evaluation.}

Table~\ref{tab:main-results} evaluates part decomposition and articulation of the recovered Parameterized 3DGS $\mathcal G_{\mathrm{param}}$. ARISE-GS achieves the highest part mIoU (0.627), joint accuracy (0.564), and full-open gIoU (0.470) among the compared methods. Compared with Particulate using original meshes, part mIoU improves by 23.4\% and joint accuracy by 43.9\%, with 2.52$\times$ as many correct joints. These results indicate improvements in both part decomposition and articulation estimation, with better geometric agreement at the full-open state. The Sonnet variant also outperforms Particulate in part mIoU and joint accuracy.

Input geometry also affects articulation recovery. For Particulate, replacing the original mesh with a watertight mesh reduces part mIoU from 0.508 to 0.392, joint accuracy from 0.392 to 0.277, and full-open gIoU from 0.346 to 0.219. This comparison shows sensitivity to geometric preprocessing within the same baseline. ARISE-GS instead operates directly on the supplied 3DGS without mesh conversion, revising part ownership and joint parameters while preserving the original Gaussian primitives.

\noindent\textbf{Efficiency and Free-form Reasoning.}
Table~\ref{tab:efficiency} separates the benefits of reusable skill execution and learned skill selection. Compared with free-form Opus, ARISE-GS increases part mIoU from 0.446 to 0.636 and joint accuracy from 0.357 to 0.591, while reducing LLM calls by 78.9\%, cost by 52.7\%, and runtime by 58.9\%. Among skill-based variants, the DQN Curator improves part mIoU and joint accuracy over Opus-ruled selection, with both averaging 2.0 LLM calls. These results show that reusable operations reduce repeated construction overhead, while context-dependent selection improves the recovered articulation.

\noindent\textbf{Qualitative Evaluation.}
Beyond identifying joints, single-state articulation must also recover joint configurations that produce coherent motion, as illustrated in Figure~\ref{fig:qualitive1}. The armoire and folding screen require separating linked movable parts, while the keyboard and digital piano contain fine-grained repeated parts. The microwave, grill, and stovetop kettle further test joint placement and opening direction. ARISE-GS recovers distinguishable part boundaries and articulated configurations across these examples; competing outputs exhibit merged or missing components, fragmented ownership, or inconsistent motion.

\begin{table}[t]
\centering
\caption{Skill evolution and native-3D evidence ablation on the subset of ARISE-GS-500 (100 objects, 517 joints). $\Delta$ is the change in correct joints from the previous row.}
\label{tab:skill-evolution}
\resizebox{\linewidth}{!}{%
\begin{tabular}{llcccc}
\toprule
Version & Key Changes & mIoU $\uparrow$ & Joints $\uparrow$ & $\Delta$ & gIoU $\uparrow$ \\
\midrule
Round 0          & Seed skills         & 0.623 & 279 & --    & 0.473 \\
Round 1          & Chain splitting     & 0.624 & 306 & $+27$ & 0.478 \\
Round 2          & Motion refinement   & 0.624 & 314 & $+8$  & 0.478 \\
Round 3          & Part splitting & 0.625 & 315 & $+1$  & 0.478 \\
Round 4          & Joint repair        & 0.625 & 322 & $+7$  & 0.478 \\
\textbf{Round 5} & Small-part recovery & \textbf{0.636} & \textbf{344} & $+22$ & \textbf{0.497} \\
\midrule
Round 5 w/o 3D   & No 3D evidence      & 0.608 & 245 & $-99$ & 0.446 \\
\bottomrule
\end{tabular}}
\end{table}

\subsection{Ablation Study}
\noindent\textbf{Skill Library Evolution.}
Table~\ref{tab:skill-evolution} examines whether validated procedural revisions improve recovery across objects. All library versions are evaluated using the same final trained Curator, isolating the effect of skill library evolution. From Round 0 (seed library) to Round 5, the number of correct joints increases by 65, with smaller gains in part mIoU and full-open gIoU. Chain splitting and small-part recovery contribute the largest joint increases. Intermediate versions also improve joints while part mIoU changes little, suggesting that reusable joint-repair procedures can improve kinematics without repeatedly redefining the segmentation. This progression supports the benefit of the accumulated library.

\begin{figure}[t]
  \centering
  \includegraphics[width=\linewidth]{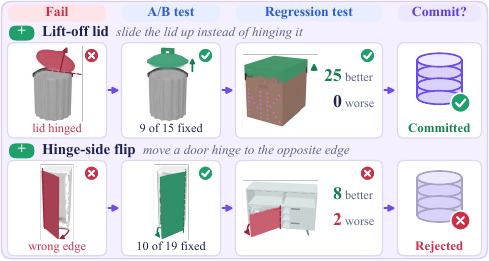}
  \caption{\textbf{Replay validation of candidate skills.}
Both candidates fix their own failure case in the A/B test; only the one passing cross-object regression checks is committed.}
  \label{fig:replay_gate}
\end{figure}

\noindent\textbf{Replay Validation Analysis.}
Figure~\ref{fig:replay_gate} illustrates the role of replay validation in skill admission. Lift-off lid improves 25 cases without regression and is committed, whereas hinge-side flip improves eight but causes two regressions and is rejected. This demonstrates how replay validation distinguishes locally successful repairs from transferable skills.

\noindent\textbf{Native-3D Evidence.}
To isolate the contribution of structural evaluation, we remove native-3D evidence from the Round 5 system while retaining its evolved skills. Correct joints decrease from 344 to 245 ($-99$), part mIoU from 0.636 to 0.608, and full-open gIoU from 0.497 to 0.446 (Table~\ref{tab:skill-evolution}). These results support the complementary roles of the two components: accumulated skills provide reusable structural operations, while geometric and motion diagnostics guide their application to the current hypothesis.

\begin{table}[t]
\centering
\caption{Curator versions (C$k$: after round $k$) and loss ablation on the ARISE-GS-500 subset (100 objects, 517 joints). All rows replay the same Planner outputs under a fixed Round 5 library; only the Curator's decisions differ. $\Delta$: change in correct joints from the previous row (versions) or from C5 (ablations).}
\label{tab:curator_s100}
\resizebox{\linewidth}{!}{%
\begin{tabular}{lcccc}
\toprule
\emph{Curator versions}& mIoU $\uparrow$ & Joints $\uparrow$ & $\Delta$ & gIoU $\uparrow$ \\
\midrule
LoRA-only                            & 0.616 & 88 &  -- & 0.472 \\
C1                                   & 0.623 & 171 & +83	     & 0.480 \\  %
C2                                   & 0.619 & 289 & $+118$ & 0.483 \\  %
C3                                   & \textbf{0.636} & 343 & $+54$ & 0.495 \\  %
C4                                   & \textbf{0.636} & 320 & $-23$ & 0.494 \\  %
C5 (full loss)                       & \textbf{0.636} & \textbf{344} & $+24$ & \textbf{0.497} \\  %
\midrule
\multicolumn{5}{l}{\emph{Loss ablation (online DQN on Round 5)}} \\
w/o conservative term                & 0.636 & 340 & $-4$   & 0.497 \\
w/o rank term                        & 0.619 & 304 & $-40$  & 0.480 \\
w/o TD                                      & 0.634 & 331 & $-13$  & 0.497 \\
w/o TD on fork actions               & 0.634 & 313 & $-31$  & 0.495 \\
w/o branch continuation transitions  & 0.636 & 295 & $-49$  & 0.499 \\
Trajectory TD only                   & 0.610 & 163 & $-181$ & 0.462 \\
\bottomrule
\end{tabular}}
\end{table}

\noindent\textbf{Curator Training and Loss Ablations.}
With the Round 5 skill library and recorded Planner outputs, Table~\ref{tab:curator_s100} isolates skill-selection learning from skill accumulation. Correct joints increase from 88 with LoRA-only selection to 171 at C1 and 344 at C5. The temporary decline at C4 is concentrated in joint correctness, while part mIoU remains stable, indicating that kinematic recovery is more sensitive to evolving skill-selection decisions than part decomposition.  Removing return ranking, TD on fork actions, or branch-continuation transitions reduces correct joints by 40, 31, and 49, respectively. Without TD, the ranking and conservative objectives still recover 331 joints, whereas trajectory-only TD reaches 163. Removing the conservative term yields a minor decrease in correct joints (344 to 340), with unchanged mIoU and gIoU. Together, these results show that same-state action comparisons and fork continuations provide complementary supervision for learning effective skill selection with a fixed library.

\begin{figure}[t]
  \centering
  \includegraphics[width=\linewidth]{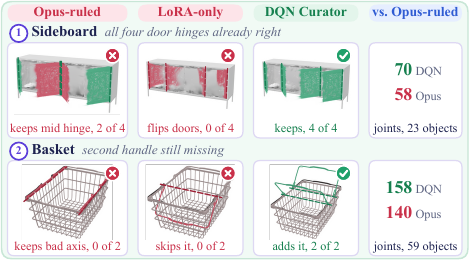}
    \caption{\textbf{State-dependent skill selection.}
    DQN preserves correct joints and recovers missing parts, unlike Opus-ruled and LoRA-only. The rightmost column compares DQN and Opus-ruled over 23 and 59 objects with similar articulation issues.}
  \label{fig:curator_cases}
\end{figure}

\noindent\textbf{State-dependent Skill Selection.}
Figure~\ref{fig:curator_cases} shows that DQN preserves all four sideboard hinges and recovers both basket joints, while Opus-ruled and LoRA-only retain errors or skip repairs. Across similar cases, DQN also recovers more correct joints (70 vs. 58 and 158 vs. 140). These results suggest that learned skill selection can guide both structural preservation and targeted recovery.

\section{Conclusion and Limitation}
\label{sec:conclusion}
We present ARISE-GS, a skill-evolving framework for recovering Parameterized 3DGS from a single static Gaussian asset while preserving its original primitives. Native-3D structural feedback guides part--joint revisions, replay validation turns local repairs into reusable skills, and a description-conditioned DQN Curator learns their state-dependent recovery value. On ARISE-GS-500, ARISE-GS achieves 0.627 part mIoU and 0.564 joint accuracy. On a 100-object subset, it further improves articulation recovery over free-form Opus while reducing LLM calls by 78.9\%. Ablations confirm complementary gains from skill evolution and learned selection. However, single-state articulation remains ambiguous under occlusion, interacting parts, and competing joint hypotheses. Closed-state inputs also leave part interiors unobserved, which a 3DGS generative model could complete. ARISE-GS focuses on rigid-part kinematics and uses annotation-based rewards during development; future work could learn verification signals from native-3D geometry and execution instead.

\clearpage
\section*{LLM Usage Statement}

ChatGPT was used to assist with manuscript organization, language editing, and discussions of research ideas and methodological feasibility. Claude was used to support code development, implementation, and debugging.

Within ARISE-GS, Claude Opus served as the LLM Planner during articulation recovery and as a skill-development agent to collect initial execution trajectories and develop and refine executable skills based on structural feedback and failure analysis. Claude Sonnet was evaluated as an alternative LLM variant for articulation recovery. Qwen3.5-0.8B was adapted with LoRA for skill selection and used as the frozen backbone of the DQN Curator with a trained action-value head.

We did not employ an autonomous end-to-end AI research workflow (e.g., AutoResearch); research objectives, methodology, experimental design, and scientific conclusions were determined by the authors. All AI-assisted work was subject to author oversight, and the authors remain responsible for the scientific claims, experimental results, and accuracy of the manuscript.

{
    \small
    \bibliographystyle{ieeenat_fullname}
    \bibliography{arise-gs_ref}
}

\suppopening
\appendix
\raggedbottom

This appendix provides the details that the main text refers to. Secs.~\ref{sec:supp-benchmark} and~\ref{sec:supp-eval} describe how ARISE-GS-500 is built and how Table~\ref{tab:main-results} is scored, including the configuration of every baseline. Sec.~\ref{sec:supp-evaluator} specifies the measurements of the native-3D evaluator, and Sec.~\ref{sec:supp-loop} follows one recovery through the loop of Sec.~\ref{sec:arisegs-parameterization}. Sec.~\ref{sec:supp-skills} documents the skill revisions and the replay validation of Sec.~\ref{sec:arisegs-evolution}, and Sec.~\ref{sec:supp-curator} gives the Curator objective of Sec.~\ref{sec:arisegs-curator} with its optimization. Sec.~\ref{sec:supp-results} adds the cost comparison settings, result breakdowns, input robustness, failure cases, and additional qualitative comparisons. Tables, figures, and equations numbered with an S belong to this appendix.

\section{ARISE-GS-500 Benchmark}
\label{sec:supp-benchmark}
ARISE-GS-500 balances category coverage and scores only joints whose child part is visible in the closed state. This section describes how its objects are selected, which joints are scored, and how the 3DGS assets are reconstructed.

\subsection{Sources and Selection}
\label{sec:supp-benchmark-sources}
\noindent\textbf{Candidate pool.}
Candidates come from PartNet-Mobility~\cite{PartNet_Mobility_SAPIENAS_Xiang2020}, ArtVIP~\cite{ArtVIPAD_Jin2025}, ACD~\cite{acd_s2ostaticopenableenhancement_iliash2024}, and Artiverse~\cite{artiverse_iliash2026}. We first convert all objects to one convention. Every object is placed in the same coordinate frame. Links connected by fixed joints are merged into a single rigid part, so every part other than the base moves relative to its parent. The closed pose is the one given by the source annotation. An object enters the pool after a review of its mesh and annotation and after its closed-state 3DGS is built (Sec.~\ref{sec:supp-benchmark-recon}). Objects are removed for reasons that cannot be repaired, such as no movable part visible in the closed state, a confirmed duplicate of another source model, or an annotation error confirmed in review. Small parts, thin parts, glass, heavy occlusion, and high joint counts are not grounds for removal. Duplicates are resolved by source model across the four datasets, so one source model contributes at most one object. The pool holds 7{,}236 eligible objects, 5{,}310 with several joints and 1{,}926 with a single joint.

\noindent\textbf{Categories.}
Source category labels that name the same kind of object are merged (for example, \emph{kettle} and \emph{stovetop kettle}, or \emph{fan} and \emph{electric fan}). The 121 source labels of the selected objects form 108 categories.

\noindent\textbf{Stratified selection.}
The 500 objects are drawn with a fixed seed in three tiers:
\begin{itemize}
    \item \textbf{General} (400 objects): multi-joint objects from the 82 categories with more than five multi-joint candidates, four or five objects per category.
    \item \textbf{Rare} (50 objects): multi-joint objects from the 25 categories with at most five multi-joint candidates, up to three objects per category.
    \item \textbf{Single-joint} (50 objects): one single-joint object from each of 50 categories.
\end{itemize}
Within a tier, each round gives one seat to every category that still has candidates, so categories receive equal shares until they run out. Within a category, candidates are ordered by a seeded shuffle. No category holds more than six objects. The selection is independent of the results of any method. Table~\ref{tab:supp-sources} lists the composition by source. We will release the full list of ARISE-GS-500 objects, with the source, category, and tier of each.

\begin{table}[tbp]
\centering
\caption{Composition of ARISE-GS-500 by source dataset. Scored parts are the movable parts evaluated in Table~\ref{tab:main-results}.}
\label{tab:supp-sources}
\small
\setlength{\tabcolsep}{4pt}
\begin{tabular}{lccc}
\toprule
Source & Objects & Categories & Scored parts \\
\midrule
Artiverse & 269 & 68 & 1{,}263 \\
PartNet-Mobility & 132 & 43 & 795 \\
ArtVIP & 73 & 29 & 234 \\
ACD & 26 & 10 & 109 \\
\midrule
Total & 500 & 108 & 2{,}401 \\
\bottomrule
\end{tabular}
\end{table}

\subsection{Closed-State Observability Filtering}
\label{sec:supp-benchmark-filter}
\noindent\textbf{Rule.}
A joint is excluded from scoring when its child part cannot be seen in the closed state. Visibility is measured on the source mesh in the closed pose. Each rigid body is covered with 800 surface samples and viewed from 96 directions distributed over the full sphere. Every triangle occludes, including glass. A sample counts as seen from a direction when its ray is unoccluded and the direction lies within $60^\circ$ of the surface normal. The visible fraction of a part is the largest share of its samples seen from any single direction, and the joint is masked when this fraction is below 1\%. The rule has no size criterion, so small but visible parts stay in the benchmark.

\noindent\textbf{Effect on scoring.}
Points assigned to a masked ground-truth part are ignored when computing IoU in each method's output representation (Sec.~\ref{sec:supp-eval-repr}), and its joint is excluded from joint metrics. A predicted part with at least half of its scoring points on masked surfaces is dropped before matching. A scored child of a masked part is attached to its nearest scored ancestor. The visibility rule masks 340 joints on 33 objects. Fully covered keys account for 272 of them, followed by interior racks, shelves, and bins.

\subsection{3DGS Reconstruction}
\label{sec:supp-benchmark-recon}
\noindent\textbf{Reconstruction.}
Each object is rendered in its closed pose with SAPIEN~\cite{PartNet_Mobility_SAPIENAS_Xiang2020} from 120 training views distributed uniformly over a sphere, at $800\times800$ pixels with a $45^\circ$ vertical field of view, on a white background and at a camera distance proportional to the object size. Transparent materials are rendered with their alpha. We train 3DGS~\cite{3dgs_Kerbl2023} with MCMC densification~\cite{3dgsmcmc_kher2024} for 15{,}000 iterations, starting from 40{,}000 initial points, with spherical harmonics of degree three and a budget of 65{,}536 Gaussians. Every asset contains exactly 65{,}536 Gaussians. The same pipeline builds the benchmark and the development assets. On 24 further views sampled on the sphere, the 500 benchmark assets reach a mean PSNR of 38.1\,dB, a mean SSIM of 0.991, and a mean mask IoU of 0.988.

\noindent\textbf{Ground-truth labels.}
For evaluation, each Gaussian receives the part label of the nearest ground-truth surface sample of the posed mesh. The observability filter of Sec.~\ref{sec:supp-benchmark-filter} removes the parts that cannot be seen. These labels are never given to a method. Each object thus comes with a closed-state mesh and a closed-state 3DGS asset as inference inputs, and with ground-truth part labels, a kinematic tree, and an open-state mesh for evaluation. ARISE-GS takes the 3DGS asset, and the mesh-based baselines take the closed-state mesh (Sec.~\ref{sec:supp-eval-baselines}).

\subsection{Development and Evaluation Splits}
\label{sec:supp-benchmark-dev}
\noindent\textbf{Development set.}
The development set consists of five rounds of 400 new objects each, drawn from the same four sources as ARISE-GS-500. It contains no evaluation object and no object that shares a source model with one. Skills are revised only from the recovery traces of these objects. Both the skill library and the Curator are fixed before evaluation.

\noindent\textbf{Ablation subset.}
The 100 objects used in Tables~\ref{tab:efficiency}--\ref{tab:curator_s100} are drawn once from ARISE-GS-500 with a fixed seed, before any benchmark result was seen. The sample keeps the proportions of source datasets and selection tiers (Sec.~\ref{sec:supp-benchmark-sources}). It covers 72 of the 108 categories, with 91 multi-joint objects and 517 scored joints. The list of this subset will be released with it.

\section{Evaluation Protocol and Baselines}
\label{sec:supp-eval}
This section defines the metrics of Table~\ref{tab:main-results} and states how each baseline is run and scored.

\subsection{Metric Definitions}
\label{sec:supp-eval-metrics}
All metrics of Table~\ref{tab:main-results} are computed per object on the scored parts (Sec.~\ref{sec:supp-benchmark-filter}).
For each method, the prediction and the ground truth are compared on the same points of its output representation (Sec.~\ref{sec:supp-eval-repr}); each point carries a ground-truth and a predicted part label. Predicted movable parts are matched one-to-one to ground-truth movable parts by the Hungarian algorithm on their pairwise IoU.

\noindent\textbf{Part mIoU.}
With $N_{\mathrm{gt}}$ ground-truth and $N_{\mathrm{pred}}$ predicted movable parts and the set $\mathcal M$ of matched pairs, the score of one object is
\begin{equation}
\mathrm{mIoU}=\frac{\mathrm{IoU}_{\mathrm{base}}+\sum_{(g,p)\in\mathcal M}\mathrm{IoU}(g,p)}{1+\max(N_{\mathrm{gt}},N_{\mathrm{pred}})} .
\label{eq:supp-miou}
\end{equation}
The base is always included, and a missed or unmatched part contributes zero, so both under- and over-segmentation lower the score. Table~\ref{tab:main-results} reports the mean over objects.

\noindent\textbf{Correct joints.}
The joint of a ground-truth part is compared with the joint of its matched predicted part. Both are read as lists of degrees of freedom (DoFs), which are paired by the Hungarian algorithm on motion kind, joint type, and axis angle. Table~\ref{tab:supp-joint-criteria} lists the conditions for one DoF.
\begin{itemize}
    \item \textbf{Axis.} The angle between the two axes, taken as undirected lines, is below $10^\circ$.
    \item \textbf{Opening direction.} Positive predicted displacement moves the part in the ground-truth opening direction.
    \item \textbf{Pivot.} We take the point of the ground-truth axis nearest to the part centroid and measure its distance to the predicted axis. The distance must be below 5\% of the object's bounding-box diagonal.
\end{itemize}
A revolute joint whose range spans a full turn is read as continuous in both ground truth and predictions. Motion limits enter the open-state evaluation below.
A part counts as one correct joint when all of its ground-truth DoFs are correct and the predicted DoFs agree in number and kind. An unmatched ground-truth part counts as incorrect.

\begin{table}[tbp]
\centering
\caption{Conditions for a correct degree of freedom, by ground-truth joint type.}
\label{tab:supp-joint-criteria}
\small
\setlength{\tabcolsep}{3pt}
\begin{tabular}{lcccc}
\toprule
GT joint & Same type & Axis $<10^\circ$ & Direction & Pivot $<5\%$ \\
\midrule
Revolute   & \checkmark & \checkmark & \checkmark & \checkmark \\
Prismatic  & \checkmark & \checkmark & \checkmark & --         \\
Continuous & \checkmark & \checkmark & --         & \checkmark \\
\bottomrule
\end{tabular}
\end{table}

\noindent\textbf{Joint accuracy.}
The number of correct joints of an object divided by its number of scored ground-truth parts, averaged over objects. Missed parts stay in the denominator. The \emph{Correct joints} column of Table~\ref{tab:main-results} is the same quantity as a count, summed over all objects.

\noindent\textbf{Parent OK.}
The number of matched ground-truth parts whose predicted parent is matched to their ground-truth parent, or whose parents are both the base.

\noindent\textbf{Open gIoU.}
We run the official evaluation code of Particulate~\cite{particulate_li2026}. Predicted and ground-truth parts are matched by centroid distance. Each side is then moved to the upper limits of its own joints along its own kinematic tree, and the generalized IoU of the axis-aligned bounding boxes is computed per part. An unmatched part receives $-1$. A predicted DoF without limits stays at rest. The score is averaged over parts and then over objects. Open states are produced only for this evaluation; no method observes them.

\subsection{Scoring Across Output Representations}
\label{sec:supp-eval-repr}
Every method is scored in the representation it outputs, as in the main text: ARISE-GS on the Gaussians of the input asset, with the ground-truth labels of Sec.~\ref{sec:supp-benchmark-recon}, and the baselines on their own mesh, box, or point outputs, with ground-truth mesh labels. The observability filter, part matching, joint criteria, and open-state evaluation are identical for all methods, and joints are compared in the object frame.

\subsection{Baseline Setup}
\label{sec:supp-eval-baselines}
We compare with methods that release inference code and trained weights and take one static state as input. Gaussian-based methods that observe several articulation states or motion address a different setting, and no single-state Gaussian-based method had released code at the time of submission. All baselines are run with their official inference code and released checkpoints. Table~\ref{tab:supp-baselines} lists how each output is scored and which objects failed.

\noindent\textbf{Input meshes.}
The \emph{original} mesh is the ground-truth mesh posed in the closed state, without merging or remeshing. The \emph{watertight} mesh is a single closed surface extracted from the unsigned distance field of the original mesh ($192^3$ grid, marching cubes, simplified to 60{,}000 faces), which removes the separation of links into connected components. Every method receives the mesh in its own normalization and orientation convention. FAMOS receives four depth views rendered from the original mesh with its own renderer ($90^\circ$ apart in azimuth, $35^\circ$ elevation, 2{,}048 points each).

\noindent\textbf{Information given to baselines.}
No baseline receives ground-truth part labels, part counts, or joints. URDF-Anything and Articulate AnyMesh require the object category as text and receive the benchmark category name, which ARISE-GS does not use. Articulate AnyMesh calls Claude Opus~\cite{opus55_claude}, the Planner model of ARISE-GS.

\noindent\textbf{Failed outputs.}
An object for which a method returns no usable output is scored as an empty prediction with all points on the base; it remains in every average and count.

\noindent\textbf{Sonnet variant.}
ARISE-GS (Sonnet) in Table~\ref{tab:main-results} changes only the Planner model; the skill library and the trained Curator are unchanged from the default ARISE-GS.

\begin{table*}[t]
\centering
\caption{Output conversion and failed cases of the baselines in Table~\ref{tab:main-results}.}
\label{tab:supp-baselines}
\footnotesize
\setlength{\tabcolsep}{4pt}
\begin{tabular}{p{0.16\textwidth}p{0.46\textwidth}p{0.33\textwidth}}
\toprule
Method & Output conversion & Failed cases \\
\midrule
Particulate~\cite{particulate_li2026} & Per-face part labels and joints & -- \\
SIMART~\cite{simart_zhang2026} & Per-face labels; fixed parts merged into the nearest movable ancestor & -- \\
ArtLLM~\cite{artllm_wang2026} & Part boxes and joints; each point takes the smallest enclosing box & -- \\
FAMOS~\cite{famos_qu2026} & Per-point labels; all parts attached to the base (no kinematic tree) & -- \\
S2O~\cite{acd_s2ostaticopenableenhancement_iliash2024} & Per-face part labels and joints & 2 objects: undefined axes, joints scored missing \\
URDF-Anything~\cite{urdf_anything_li2026} & Per-point part masks; joints parsed from the generated text & 30 objects: unparsable answer, empty prediction \\
Articulate AnyMesh~\cite{ArticulateAnymesh_Qiu2025} & Per-face part labels and joints & 3 objects: empty base, empty prediction \\
\bottomrule
\end{tabular}
\end{table*}

\section{Native-3D Structural Evaluator}
\label{sec:supp-evaluator}

The evaluator turns a part--joint hypothesis into geometric checks on the input asset. It reads only the Gaussian centers, opacities, colors, and part assignments: contact measurements locate where each part is supported, and motion probes test whether the part can move about its proposed joint. Each measurement is compared with a fixed threshold given below, and the same thresholds apply to every object.

\subsection{Static Geometric Evidence}
\label{sec:supp-evaluator-static}
\noindent\textbf{Voxel table.}
Gaussians with opacity above 0.2 are treated as visible. Their centers are binned into a sparse voxel table whose voxel edge is 1.2\% of the object's bounding-box diagonal (about four times the mean nearest-neighbor spacing of visible Gaussian centers across our 3DGS assets). Each occupied voxel stores the part that owns its Gaussians, or a \emph{shared} mark when several parts meet in it. The table is built once per hypothesis, and occupancy and proximity queries are look-ups of voxel keys.

\noindent\textbf{Contact.}
A Gaussian of a part is in contact when one of the 27 voxels around it holds another part. From the contact set we record its share of the part, its center, its side of the part, and its shape from the eigenvalues of its covariance (compact, line, face, or spread). For a part with almost no contact the search widens to two voxels, which finds thin supports such as a stem. For a revolute joint we also record the distance from the contact center to the hinge line, in part sizes, and the angle between the hinge axis and a line-shaped contact. These readings tie the joint axis and pivot to where the part actually meets the body.

\noindent\textbf{Free directions.}
The part is shifted by three voxels along each of the six axis directions. A direction is free when at most 5\% of the part newly enters voxels of other parts. A blocked shift identifies nearby geometry in that direction. The free directions indicate feasible prismatic axes.

\noindent\textbf{Boundaries and connected pieces.}
At a proposed boundary between two parts, the evaluator relates the gap and the color change across the boundary to the local Gaussian spacing and appearance. It also counts the connected voxel components of each part, because a part split into two separate pieces can be two movable parts.

\subsection{Counterfactual Motion Probes}
\label{sec:supp-evaluator-motion}
Each probe simulates moving the part's Gaussians under the hypothesized joint, using their transformed centers for the geometric checks while leaving the original asset unchanged. Let $P_k$ be the centers of part $k$, $h$ the voxel edge, $v(\mathbf x)$ the voxel of a point, $\mathcal O_k$ the set of voxels that hold other parts, and $T_\delta$ the rigid motion of the joint of part $k$ at displacement $\delta$.

\noindent\textbf{Overlap under motion.}
A revolute part is rotated by $15^\circ$, $45^\circ$, and $90^\circ$ (capped at its predicted range) in the written direction and by $15^\circ$ and $45^\circ$ in the opposite direction. A prismatic part is translated by 25\%, 50\%, and 100\% of its predicted travel, and by 25\% and 50\% in the opposite direction. At each displacement we measure the share of the part that enters voxels of other parts. Gaussians that already sit in such voxels at rest are excluded, so the measure counts only \emph{newly introduced} overlap:
\begin{equation}
\omega_k(\delta)=\frac{\bigl|\{\mathbf x\in P_k:\ v(T_\delta\mathbf x)\in\mathcal O_k,\ v(\mathbf x)\notin\mathcal O_k\}\bigr|}{|P_k|}.
\label{eq:supp-overlap}
\end{equation}

\noindent\textbf{Opening direction.}
The evaluator measures overlap in both directions. The joint-fitting operations reverse the proposed direction only when the opposite yields fewer than 70\% as many overlapping Gaussians and a reduction exceeding 2\% of the part's Gaussians. For flat panels and sliding parts, the evaluator also measures overlap against the rest of the object with its enclosed interior filled: a voxel counts as solid when occupied voxels lie on both sides of it along all three axes. For flat panels, this filled-body check also compares $90^\circ$ swings in both directions. The joint-fitting operations reverse a direction that puts at least 40\% of the part in the body and at least 30 percentage points more than the opposite one.

\noindent\textbf{Hinge-adjacent anchoring.}
A hinged part must stay attached where it meets the body. The part is rotated by $15^\circ$ and the displacement of its contact Gaussians is measured in voxels. With $C_k\subseteq P_k$ the contact Gaussians of the part, we record the anchor displacement
\begin{equation}
\alpha_k=\operatorname{perc}_{5}\bigl\{\|T_{15^\circ}\mathbf x-\mathbf x\|/h:\ \mathbf x\in C_k\bigr\}
\label{eq:supp-anchor}
\end{equation}
and the share of the contact that moves less than one voxel. A hinge on the contact keeps part of it in place; a hinge elsewhere tears the whole contact away. For a prismatic part we record the share of its contact that is still in contact after a quarter of the travel. The joint-fitting operations place the pivot of a hinge on the hinge-side strip of the part (the 5\% band nearest the hinged edge), which keeps the pivot on the part for sloped lids and curved doors.

\noindent\textbf{Rotational symmetry.}
For a candidate continuous joint, we measure how closely the rotated part falls onto the original one. The part is rotated by $30^\circ$ and $90^\circ$ about its axis, and we take the median distance from the rotated Gaussians to the nearest Gaussian of the unrotated part, with $R_\varphi$ the rotation by $\varphi$ about the joint axis:
\begin{equation}
\sigma_k(\varphi)=\operatorname*{median}_{\mathbf x\in P_k}\ \min_{\mathbf x'\in P_k}\|R_\varphi\mathbf x-\mathbf x'\|/h.
\label{eq:supp-spin}
\end{equation}
A small residual means the part is symmetric about the proposed axis, so the rotation is consistent with its geometry.

\subsection{Diagnostics Interpretation}
\label{sec:supp-evaluator-output}

The Receipt records these measurements for each part and the checks they fail. The measurements complement each other: a hinge that introduces little overlap in either direction but tears the part off the body when it rotates is rejected by the anchor displacement. A failed part, joint, or motion check makes the corresponding repair skill eligible.

\begin{figure}[tbp]
\centering
\includegraphics[width=\linewidth]{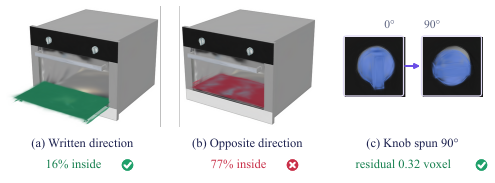}
\caption{Evaluator readings on the microwave of Fig.~\ref{fig:qualitive1}. (a, b) The door swung $90^\circ$ in its written and opposite directions; red marks Gaussians inside the filled body. The written direction leaves 16\% of the door inside against 77\%, so it is kept. (c) A knob spun $90^\circ$ about its recovered axis maps onto itself.}
\label{fig:supp-diag}
\end{figure}

\noindent\textbf{Door and knob of a microwave.}
Figure~\ref{fig:supp-diag} applies these readings to the microwave of Fig.~\ref{fig:qualitive1}. Swung $90^\circ$ in its written direction, the door keeps 16\% of its Gaussians inside the filled body; swung the opposite way, 77\% of it lies inside, so the written direction is kept. Its hinge-side contact moves 0.12 voxels when the door rotates by $15^\circ$. Spinning a knob by $30^\circ$ and $90^\circ$ leaves median residuals of 0.23 and 0.32 voxels, both below one voxel.

\noindent\textbf{Ablation without 3D evidence.} The \emph{Round 5 w/o 3D} row of Table~\ref{tab:skill-evolution} switches off the measurements of this section in the Round 5 system. Applicability conditions and verification checks that read them are disabled, opening directions are not checked by overlap, and hinge pivots are placed from the bounding box of the part.

\section{Plan--Curator--Executor--Receipt Loop}
\label{sec:supp-loop}
This section follows the loop of Sec.~\ref{sec:arisegs-parameterization} from a Planner proposal to a retained edit and then traces one recovery.

\subsection{From a Proposal to an Executable Edit}
\noindent\textbf{Planner proposal.}
The Planner uses renders and projections of Gaussian centers to propose a parent, mask, and joint template with its limit for each moving part. The masks assign the original Gaussians to parts, defining the ownership map $p$ of Eq.~(\ref{eq:arisegs-representation}); unclaimed Gaussians remain on the base. Each mask is a region in the object's 3D frame, and a Gaussian joins the part when its center lies inside it, so no 2D segmentation model is involved. The Executor fits the axis and pivot of each joint to the part's Gaussians and checks the opening direction with the motion probes of Sec.~\ref{sec:supp-evaluator-motion}. When needed, the Planner reviews the resulting parts and motions and may revise its proposal or outline a missed part for the Executor to lift to the original Gaussians. An outline drawn in a render is lifted to the visible Gaussians that project inside it. The resulting part--joint hypothesis and evaluator diagnostics give the Curator a choice among applicable skills and the no-op.

\noindent\textbf{Skill selection.}
At each decision, the Curator scores the applicable skills and the no-op for the current hypothesis, using each candidate's description, evaluator diagnostics, and the preceding Receipt. Its learned action value estimates the outcome of continuing recovery after that choice, combining final structural quality with LLM-call cost. The Curator selects the highest-valued action for the Executor.

\noindent\textbf{Execution and feedback.}
When the Curator selects an edit, the Executor updates $p$, the kinematic tree $\mathcal T$, or both; Eq.~(\ref{eq:arisegs-forward-kinematics}) still poses the same input Gaussians. The spherical-harmonic coefficients of a moved Gaussian are rotated with its part, so view-dependent color follows the surface. The edit is retained only if it executes successfully and its skill verification conditions hold on the evaluator diagnostics of the edited hypothesis; otherwise the Executor restores the preceding hypothesis. The Receipt records the attempted edit, resulting diagnostics, retention decision, and unresolved issues for the next decision. These diagnostics make repair skills eligible at the next decision. The no-op leaves the hypothesis unchanged for that decision; recovery terminates only when no decisions remain pending.

\subsection{Worked Example}
\label{sec:supp-loop-example}

\begin{figure}[tbp]
\centering
\setlength{\tabcolsep}{1pt}
\begin{tabular}{ccc}
\includegraphics[width=0.29\linewidth,trim=0 20 0 20,clip]{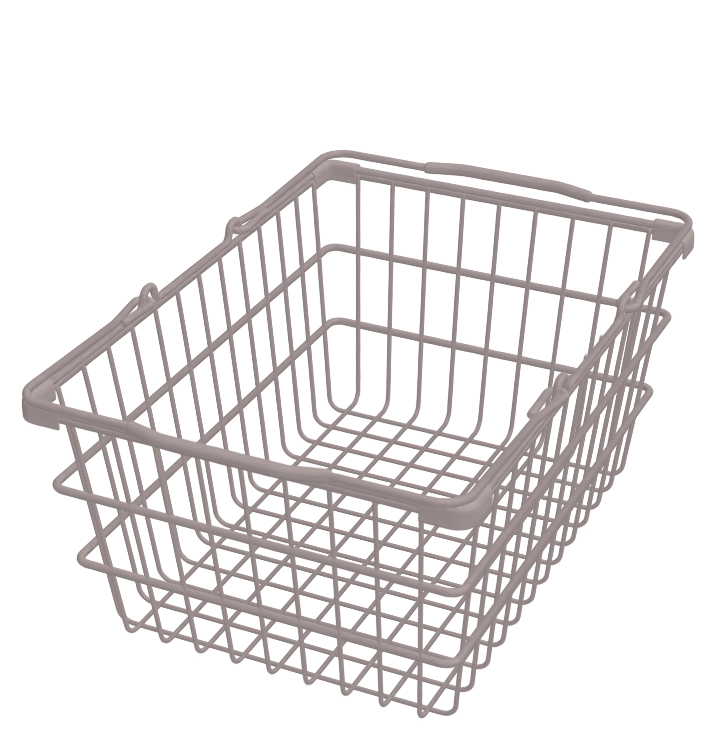} &
\includegraphics[width=0.29\linewidth,trim=0 20 0 20,clip]{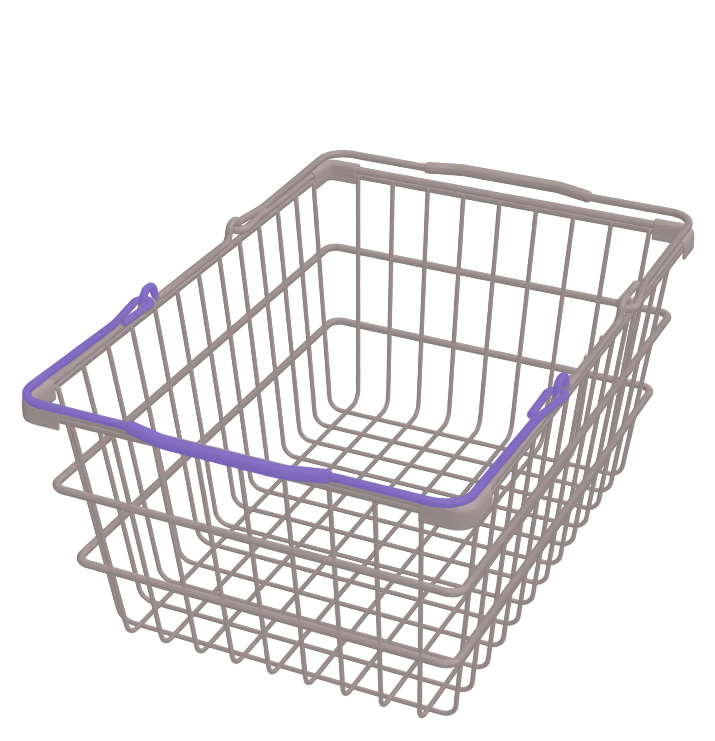} &
\includegraphics[width=0.29\linewidth,trim=0 20 0 20,clip]{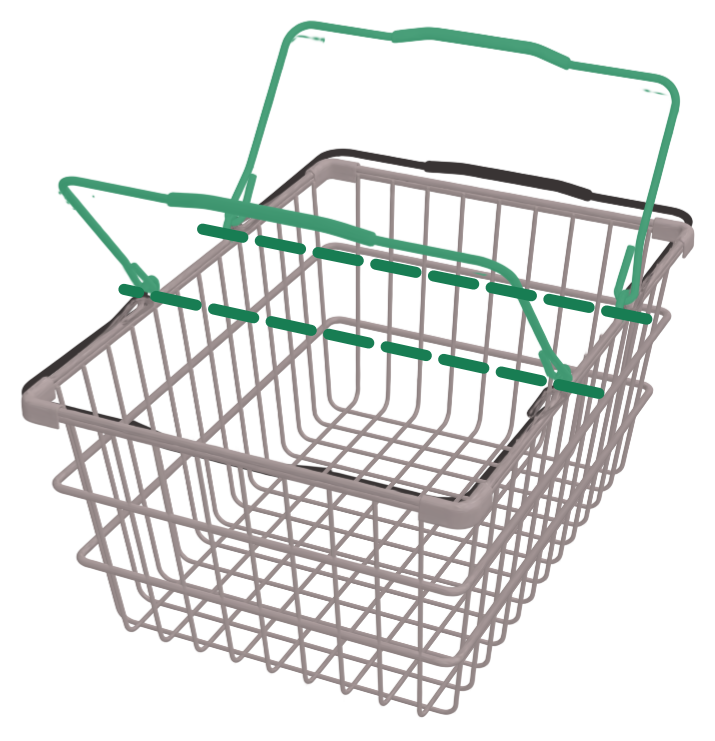} \\
\small (a) Input 3DGS & \small (b) One handle & \small (c) Final \\
\end{tabular}
\caption{Worked example. (a) Closed-state input. (b) First replacement handle, shown in color. (c) Final Parameterized 3DGS with both handles opened about their recovered axes (dashed); after the second handle is added, the Curator selects the no-op, keeping the revised axes.}
\label{fig:supp-trace}
\end{figure}

Figure~\ref{fig:supp-trace} follows recovery of the wire basket in Fig.~\ref{fig:curator_cases}. The Planner revises its initial $y$-axis hinge proposal to $x$-axis hinges; panel (b) shows the first replacement handle. With the second handle still missing, the Curator selects the action that adds it over the no-op. The Executor applies the edit, and the resulting diagnostics and Receipt inform the next decision. With both handles present, the Curator selects the no-op at the remaining joint-repair decisions, preserving the revised axes. After all decisions are processed, the final hypothesis recovers both handle joints with two LLM calls.

\section{Skill Library and Evolution}
\label{sec:supp-skills}
This section lists the revisions behind the library versions of Table~\ref{tab:skill-evolution} and the replay decisions of Sec.~\ref{sec:arisegs-evolution}.

\noindent\textbf{Changes per round.}
A skill version specifies applicability, inputs, executable operations, and verification conditions (Sec.~\ref{sec:arisegs-evolution}). The library versions of Table~\ref{tab:skill-evolution} are evaluated with the same final trained Curator. They differ in these components, and their conditions and checks draw on the measurements of the native-3D evaluator (Sec.~\ref{sec:supp-evaluator}). The principal revisions are:
\begin{itemize}
    \item \textbf{Round 1, chain splitting.} \texttt{split\_chain} splits a part that consists of two links in series.
    \item \textbf{Round 2, motion refinement.} The joint-fitting operations are refined using filled-interior overlap checks for opening direction and hinge-side geometry for pivot localization. A repair skill is also added for continuous parts carried by a thin stem.
    \item \textbf{Round 3, part splitting.} The \texttt{split\_pieces} skill and its connected-piece check are added to separate adjacent press controls merged into one part.
    \item \textbf{Round 4, joint repair.} Six joint-repair skills are added that correct the opening direction, axis, or type of a joint, including the lift-off lid of Table~\ref{tab:supp-replay-cases}.
    \item \textbf{Round 5, small-part recovery.} The library procedures for lifting small outlines and for separating rows of keys are revised to cover small controls such as panel buttons.
\end{itemize}

\subsection{Example Skill Specification}
\label{sec:supp-skills-card}
A skill version specifies applicability, inputs, executable operations, and verification conditions. Table~\ref{tab:supp-card} shows these four components for \texttt{split\_pieces}, the skill introduced in the main text for two adjacent push buttons that were merged into one part.

\begin{table}[tbp]
\centering
\caption{Specification of \texttt{split\_pieces} (version 0.1.0).}
\label{tab:supp-card}
\small
\setlength{\tabcolsep}{4pt}
\begin{tabular}{@{}lp{0.745\linewidth}@{}}
\toprule
Component & Content \\
\midrule
Applicability & The evaluator finds that a pressed part consists of two separate connected pieces of similar size \\
Inputs        & The name of the part \\
Operations    & Find the part's two connected pieces; cut the part into them; give each piece the original part's press joint through its own center; the larger piece keeps the name, the other becomes a new part \\
Verification  & Checks on the size of the part, the relative sizes of the two pieces, and their side-by-side placement across the press direction. Otherwise the part stays unchanged and the Receipt states why \\
\bottomrule
\end{tabular}
\end{table}

\subsection{Additional Replay-Validation Cases}
\label{sec:supp-skills-replay}
Table~\ref{tab:supp-replay-cases} lists five candidate skills in the format of Fig.~\ref{fig:replay_gate}.

\begin{table}[tbp]
\centering
\caption{Replay validation of five candidate skills. $\operatorname{ABPass}$ and $\operatorname{RegPass}$ are the two conditions of Sec.~\ref{sec:arisegs-evolution}: ABPass requires the candidate to resolve the triggering failure and improve final articulation both from the saved failure state and in a fresh recovery from the initial closed state; RegPass requires no measurable regression in paired replay on development objects. Improved and Regressed count the development objects that get better or worse in that replay. A candidate is committed only when both conditions hold. A dash marks rejection at $\operatorname{ABPass}$.}
\label{tab:supp-replay-cases}
\small
\setlength{\tabcolsep}{3pt}
\resizebox{\linewidth}{!}{%
\begin{tabular}{lccccl}
\toprule
Candidate & $\operatorname{ABPass}$ & Improved & Regressed & $\operatorname{RegPass}$ & Decision \\
\midrule
Lift-off lid             & \checkmark & 25 & 0 & \checkmark & Committed \\
Part splitting           & \checkmark & 3  & 0 & \checkmark & Committed \\
\midrule
Hinge-side flip          & \checkmark & 8  & 2 & $\times$   & Rejected \\
Mount-direction fix      & $\times$   & -- & -- & --         & Rejected \\
Mirrored-direction fix   & $\times$   & -- & -- & --         & Rejected \\
\bottomrule
\end{tabular}}
\end{table}

\noindent\textbf{Committed.}
Part splitting (Sec.~\ref{sec:supp-skills-card}) satisfies $\operatorname{ABPass}$ and improves three objects without regression in paired replay, so it is committed, and so is the lift-off lid.

\noindent\textbf{Rejected.}
The hinge-side flip satisfies $\operatorname{ABPass}$ but regresses two objects in paired replay, as shown in the main text, so $\operatorname{RegPass}$ fails. The two direction fixes do not satisfy $\operatorname{ABPass}$ and are therefore rejected.

\section{Curator Training Details}
\label{sec:supp-curator}
This section gives the inputs of the Curator, its two training stages, and the exact definitions of the terms of Eq.~(\ref{eq:curator-loss}) behind the comparisons in Table~\ref{tab:curator_s100}.

\subsection{State and Action Encoding}
\label{sec:supp-curator-encoding}

The state text summarizes the Planner's objective, the current part hierarchy and joints with their diagnostics, earlier choices, and the preceding Receipt. Each candidate skill is described by its name and target; joint-repair descriptions also specify the current and proposed joint.

\noindent\textbf{Native-3D evidence.}
A candidate that edits one part carries a numeric vector $\mathbf e_a\in\mathbb R^{138}$ with the evaluator's readings of that part under its current joint and under the proposed one, such as contact and overlap under motion (Sec.~\ref{sec:supp-evaluator}). For joint-repair skills, these measurements are computed from temporary joint hypotheses before Curator selection, without modifying the current structure. The measurements are standardized using training-set statistics and clipped \mbox{(Table~\ref{tab:supp-hparams})}. Candidates without such measurements use a zero vector, with a separate indicator marking their absence.

The frozen LoRA-adapted backbone encodes the state and each candidate description separately. A shared multilayer perceptron combines these embeddings with the evidence vector and its presence indicator to predict an action value. Its two ReLU hidden layers have 512 and 256 units.

\subsection{LoRA Adaptation Stage}
\label{sec:supp-curator-lora}
Before the head is trained, the text-only Qwen3.5-0.8B backbone is adapted to skill selection with LoRA (rank 16, $\alpha=32$). The input is the decision state followed by the eligible skills as lettered options. Supervision comes from same-state forks: the adapter learns to maximize the probability of the options with the best structural change after that step (correct joints first, then part mIoU); when all options tie, the label is a choice by Opus,
\begin{equation}
\mathcal L_{\mathrm{LoRA}}=-\log\sum_{a\in\mathcal A^\star(s)}P_\phi(a\mid s),
\label{eq:supp-lora}
\end{equation}
where $\mathcal A^\star(s)$ is the set of best options at state $s$ and $P_\phi$ is the distribution over the option letters. Training uses a learning rate of $10^{-4}$ for four epochs. To keep the model from preferring any option position, option scores are averaged over the cyclic orderings of the options. The LoRA-adapted backbone is then frozen and supplies the state and candidate embeddings to the DQN action-value head (Sec.~\ref{sec:supp-curator-encoding}). The \emph{LoRA-only} ablation of Table~\ref{tab:curator_s100} instead selects the highest-scoring option using that backbone alone.

\subsection{Same-State Fork Construction}
\label{sec:supp-curator-forks}
\noindent\textbf{Origins.}
Every Curator decision of a recorded recovery is a potential origin $o$, with its state $s_o$ and eligible set $\mathcal A(s_o)$.

\noindent\textbf{Restoring the state.}
The saved decision state is restored, so all branches of an origin start from the same Gaussian asset, structural hypothesis, and pre-action context.

\noindent\textbf{Fork actions.}
Eligible actions other than the recorded one are executed from the restored state. Each action uses its own required parameters, and any LLM calls incurred during execution are included in its return.

\noindent\textbf{Continuation and return.}
After its fork action, every branch continues with the same Curator that recorded the origin until recovery terminates, so each fork action has an observed return. For a branch $a$ with $L$ transitions, terminal hypothesis $H_T$, and $n_k$ LLM calls at transition $k$, substituting the reward of Eq.~(\ref{eq:arisegs-reward}) into the return of Eq.~(\ref{eq:arisegs-fork-return}) gives
\begin{equation}
G_o^a = \gamma^{L-1} U(H_T)
       - 0.01 \sum_{k=0}^{L-1} \gamma^k n_k .
\label{eq:supp-return}
\end{equation}
The first term is the discounted utility of the final hypothesis (Eq.~(\ref{eq:arisegs-utility})), and the second is the discounted penalty for the LLM calls spent on the way.

\subsection{Loss Terms}
\label{sec:supp-curator-loss}
\noindent\textbf{\boldmath Origin weights $w_{i\mid o}$.}
At origin $o$, $\mathcal B(o)$ contains the recorded action, fork actions, and fork continuations. Let $\mathcal A_o$ be the origin actions, $\mathcal F_o$ the forks with continuations, and $L_b$ the continuation length of branch $b$.
\begin{equation}
w_{i\mid o}=
\begin{cases}
\dfrac{1}{|\mathcal A_o|} & \text{$i$ is an action at $s_o$},\\[2.2ex]
\dfrac{1}{|\mathcal F_o|\,L_b} & \text{$i$ is a later transition of $b$}.
\end{cases}
\label{eq:supp-weights}
\end{equation}
The origin actions compare alternatives at the same state, while the branch-continuation transitions propagate rewards through later recovery steps. Each group contributes TD losses with unit total weight: origin actions are averaged, and continuation transitions are averaged within each branch and then across branches, so longer branches do not dominate. $\mathbb E_o$ averages over the origins in a batch.

\noindent\textbf{\boldmath Conservative term $\mathcal L_{\mathrm{cons}}$.}
Let $\mathcal C(o)\subseteq\mathcal B(o)$ be the transitions in states where only the behavior action $a_i$ was measured, excluding protocol-imposed stops. It discourages overestimating unexecuted actions relative to $a_i$:
\begin{equation}
\mathcal L_{\mathrm{cons}}=\mathbb E_o\!\Bigg[\sum_{i\in\mathcal C(o)}w_{i\mid o}\Bigl(\log\!\!\sum_{a\in\mathcal A(s_i)}\!\!e^{Q_\theta(s_i,a)}-Q_\theta(s_i,a_i)\Bigr)\Bigg].
\label{eq:supp-cons}
\end{equation}

\noindent\textbf{\boldmath Ranking term $\mathcal L_{\mathrm{rank}}$.}
Let $\mathcal P_o=\{(a,b):G_o^a-G_o^b\geq0.01\}$ be the ordered pairs of actions at $s_o$ whose observed returns differ by at least the preference margin. The term asks the head to order them correctly:
\begin{equation}
\mathcal L_{\mathrm{rank}}=\mathbb E_o\!\Bigg[\frac{1}{|\mathcal P_o|}\sum_{(a,b)\in\mathcal P_o}\!\!\operatorname{softplus}\bigl(Q_\theta(s_o,b)-Q_\theta(s_o,a)\bigr)\Bigg].
\label{eq:supp-rank}
\end{equation}
Origins without such a pair contribute zero.

\subsection{Hyperparameters}
\label{sec:supp-curator-hparams}
Table~\ref{tab:supp-hparams} lists the hyperparameters used to train the Curator.

\begin{table}[tbp]
\centering
\caption{Curator training hyperparameters. The first four rows restate values from the main text.}
\label{tab:supp-hparams}
\small
\begin{tabular}{lc}
\toprule
Hyperparameter & Value \\
\midrule
Discount $\gamma$ & 0.99 \\
LLM-call penalty per call & 0.01 \\
Unmatched-part weight in $U(H)$ & 0.1 \\
Fork preference margin & 0.01 \\
$\lambda_{\mathrm{cons}}$ & 0.1 \\
$\lambda_{\mathrm{rank}}$ & 1.0 \\
Standardized-evidence clipping & $[-8,8]$ \\
Optimizer & AdamW \\
Learning rate / weight decay & $10^{-4}$ / $10^{-4}$ \\
Batch size & 64 origins \\
Training steps & 4{,}000 \\
Target-head update & copy every 200 steps \\
Gradient clipping (norm) & 5.0 \\
LoRA rank / $\alpha$ & 16 / 32 \\
\bottomrule
\end{tabular}
\end{table}

\section{Additional Results}
\label{sec:supp-results}
This section describes the systems of Table~\ref{tab:efficiency}, splits the main results by object properties, tests input 3DGS robustness, and shows failure cases and additional qualitative comparisons.

\subsection{Cost and Efficiency}
\label{sec:supp-results-cost}
The three systems compared in Table~\ref{tab:efficiency} use the same LLM, Claude Opus~\cite{opus55_claude}, receive the same closed-state 3DGS, and are scored with the protocol of Sec.~\ref{sec:supp-eval}. They differ in how the LLM is used.

\noindent\textbf{Free-form Opus.}
The model receives only the 3DGS file and a task description: segment every Gaussian into the base or one movable part and give each movable part a joint with type, axis, pivot, and limits. It has no skill library and no project tools. It works in a sandbox with a shell and Python, including a 3DGS rasterizer, where it writes and runs its own analysis code and may inspect the images it renders. It receives no mesh, image, label, or category name, and it outputs the same representation as ARISE-GS. A run ends when the model declares its output final. Figure~\ref{fig:supp-freeform-prompt} reproduces the task prompt.

\begin{figure*}[tbp]
\scriptsize
\begin{verbatim}
You are given one static 3D Gaussian Splatting (3DGS) object captured in its closed (rest) state. Infer its
  articulated structure: which parts can move, and how.
## Input
- `/work/input/gs.ply` -- a standard 3DGS PLY: per Gaussian `x y z`, `nx ny nz`, `f_dc_0..2`, `f_rest_*` (SH),
  `opacity` (pre-sigmoid), `scale_0..2` (log), `rot_0..3` (quaternion wxyz). Coordinates are in the asset's own
  units; `+z` is up.
- Nothing else. There is no mesh, no image, no label, no category name. Work only from this file.
## What to produce
Segment every Gaussian into either the fixed base or one movable part, and give each movable part a joint.
Write two files into `/work/output/`:
1. `part_labels.npy` -- integer array of shape `(N,)`, in the same order as the Gaussians in `gs.ply` (N = number
  of Gaussians). `0` = fixed base, `k >= 1` = movable part `k`.
2. `articulation.json`:
{"n_gaussians": N, "frame": {"up": "+z", "unit": "asset"}, "parts": [{"label": 1, "name": "short_name", "parent":
  "base", "joint": {"type": "revolute | prismatic | continuous", "axis": [ax, ay, az], "origin": [ox, oy, oz],
  "limits_predicted": [0.0, upper]}}]}
- One entry in `parts` per movable label. `parent` is `"base"` or the `name` of another part (for a part mounted
  on a moving part).
- `axis` is a unit vector in the input frame. Its sign must be such that a **positive** joint value **opens** the
  part (moves it away from the closed state).
- `origin` is a point on the rotation axis (revolute / continuous); for prismatic it may be any point on the part.
- `limits_predicted` is in radians (revolute) or asset units (prismatic); omit it for continuous joints.
- If you find no movable part, write all-zero labels and `"parts": []`.
## Environment and tools
There are no project tools. You may write and run any code you like (Bash, Python) inside `/work/`.
- Python with GPU: `python` -- torch (CUDA), numpy, scipy, scikit-learn, scikit-image, open3d, opencv, Pillow,
  imageio, matplotlib, plyfile, `diff_gaussian_rasterization` (a working 3DGS rasterizer). `gsplat` is installed.
- You can view images you save (PNG/JPG) with the Read tool.
- No internet access for code or models: do not download packages, weights or repositories.
## Finish
When both output files exist and you are satisfied, check that `part_labels.npy` has exactly N entries and that
  every non-zero label has a `parts` entry, then stop. End with a 3-5 line summary: the parts you found, their
  joint types, and how confident you are.
\end{verbatim}
\vspace{-4pt}
\caption{Task prompt of Free-form Opus in Table~\ref{tab:efficiency}.}
\label{fig:supp-freeform-prompt}
\end{figure*}

\noindent\textbf{Opus-ruled skill.}
This system uses the Round~5 library, the Planner, and the Executor of ARISE-GS. It differs only in the selection step: skills are applied in a fixed order written by Opus, without the Curator.

\noindent\textbf{ARISE-GS.}
The full system uses the same library and lets the DQN Curator select the skills. The Curator is a local model and adds no LLM call.

\noindent\textbf{Measurements.}
LLM calls are the calls to Opus per object, cost is the price of their input and output tokens, and time is the wall-clock time per object including the latency of the LLM. Free-form recovery averages 9.5 calls per object, whereas both skill-based systems average 2.0. At this matched call count, replacing the fixed order with the learned Curator raises part mIoU from 0.592 to 0.636 and the object-averaged joint accuracy from 0.520 to 0.591.

\subsection{Breakdown of the Main Results}
\label{sec:supp-results-breakdown}
We split the ARISE-GS row of Table~\ref{tab:main-results} by properties of the objects. Every split sums to the totals of Table~\ref{tab:main-results} (1{,}527 correct joints on 2{,}401 scored parts).

\noindent\textbf{By object complexity.}
Table~\ref{tab:supp-by-structure} partitions the 500 objects by joint count and, separately, by kinematic structure. ARISE-GS leads Particulate in part mIoU, joint accuracy, and correct joints in every group.

\begin{table}[tbp]
\centering
\caption{Results by joint count and kinematic structure. \mbox{ARISE-GS} leads Particulate in every group. J counts correct joints, totaling 1{,}527 and 606 as in Table~\ref{tab:main-results}.}
\label{tab:supp-by-structure}
\setlength{\tabcolsep}{4pt}
\resizebox{\linewidth}{!}{%
\begin{tabular}{lccccccc}
\toprule
 & & \multicolumn{3}{c}{ARISE-GS} & \multicolumn{3}{c}{Particulate} \\
\cmidrule(lr){3-5}\cmidrule(lr){6-8}
Group & Obj. & mIoU & Acc. & J & mIoU & Acc. & J \\
\midrule
\multicolumn{8}{l}{\emph{Joints per object}} \\
1         & 50  & 0.725 & 0.600 & 30  & 0.638 & 0.500 & 25  \\
2--3      & 265 & 0.660 & 0.508 & 312 & 0.591 & 0.444 & 271 \\
4--6      & 98  & 0.600 & 0.628 & 252 & 0.453 & 0.357 & 147 \\
7--9      & 29  & 0.560 & 0.667 & 154 & 0.335 & 0.281 & 62  \\
$\geq$10  & 58  & 0.467 & 0.632 & 779 & 0.199 & 0.173 & 101 \\
\midrule
\multicolumn{8}{l}{\emph{Kinematic structure}} \\
Single joint        & 50  & 0.725 & 0.600 & 30      & 0.638 & 0.500 & 25  \\
All joints on base  & 305 & 0.636 & 0.635 & 1{,}163 & 0.489 & 0.424 & 396 \\
Nested joints       & 145 & 0.573 & 0.403 & 334     & 0.504 & 0.286 & 185 \\
\bottomrule
\end{tabular}}
\end{table}

\noindent\textbf{By joint type.}
ARISE-GS recovers more correct joints than Particulate for every ground-truth joint type, including parts with several degrees of freedom (Table~\ref{tab:supp-by-type}).

\begin{table}[!htb]
\centering
\caption{Correct joints by ground-truth joint type. ARISE-GS leads Particulate on every type.}
\label{tab:supp-by-type}
\small
\setlength{\tabcolsep}{2pt}
\begin{tabular}{lccccc}
\toprule
 & Revolute & Prismatic & Continuous & Multi-DoF & All \\
\midrule
Scored parts & 673 & 1{,}199 & 492 & 37 & 2{,}401 \\
ARISE-GS     & 332 & 838     & 346 & 11 & 1{,}527 \\
Particulate  & 210 & 188     & 208 & 0  & 606 \\
\bottomrule
\end{tabular}
\end{table}

\subsection{Input 3DGS Robustness}
\label{sec:supp-input-robust}
Table~\ref{tab:main-results} shows that input geometry affects mesh-based recovery. We therefore test whether ARISE-GS keeps its lead when its own 3DGS input is reconstructed less well. We run the fixed Round~5 system on the 100-object subset with two weaker reconstructions of the same objects, one trained from 12 views instead of 120 and one limited to 16{,}384 Gaussians instead of 65{,}536 (Sec.~\ref{sec:supp-benchmark-recon}). Both are trained for 7{,}000 iterations instead of 15{,}000, starting from the standard 40{,}000 initial points with 12 views and from 16{,}384 points with the smaller budget. Per-object PSNR ranges from 22.56 to 47.40\,dB for the standard assets, 21.57 to 41.47\,dB with 12 views, and 20.67 to 46.15\,dB with 16{,}384 Gaussians. Predicted labels are transferred to the standard asset by nearest visible Gaussian (opacity above 0.2, Sec.~\ref{sec:supp-evaluator-static}) and joints are kept unchanged, so all rows share the scoring points and labels, and regions a weaker reconstruction misses still count.

\begin{table}[h]
\centering
\caption{ARISE-GS under weaker input reconstructions on the 100-object subset (517 scored joints). With 12 training views or 16{,}384 Gaussians, it still exceeds every baseline. The Standard row repeats the ARISE-GS results of Tables~\ref{tab:efficiency} and~\ref{tab:skill-evolution}, and the baseline rows are the runs of Table~\ref{tab:main-results} evaluated on this subset. PSNR is the subset mean in dB.}
\label{tab:supp-input-robust}
\small
\setlength{\tabcolsep}{2pt}
\resizebox{\linewidth}{!}{%
\begin{tabular}{lccccc}
\toprule
Method / Input & PSNR $\uparrow$ & mIoU $\uparrow$ & Joint Acc. $\uparrow$ & Joints $\uparrow$ & gIoU $\uparrow$ \\
\midrule
\multicolumn{6}{l}{\emph{ARISE-GS (3DGS input)}} \\
Standard & 38.05 & 0.636 & 0.591 & 344 & 0.497 \\
12 views & 33.64 & 0.581 & 0.528 & 315 & 0.432 \\
16{,}384 Gaussians & 36.79 & 0.606 & 0.594 & 338 & 0.447 \\
\midrule
\multicolumn{6}{l}{\emph{Baselines (original mesh unless noted)}} \\
Particulate & -- & 0.464 & 0.357 & 126 & 0.291 \\
Particulate, watertight mesh & -- & 0.346 & 0.261 & 89 & 0.157 \\
SIMART & -- & 0.257 & 0.076 & 23 & 0.044 \\
ArtLLM & -- & 0.220 & 0.086 & 26 & 0.050 \\
FAMOS, 4 views & -- & 0.228 & 0.010 & 3 & 0.076 \\
S2O & -- & 0.231 & 0.032 & 15 & 0.109 \\
URDF-Anything & -- & 0.167 & 0.042 & 10 & $-$0.048 \\
Articulate AnyMesh & -- & 0.355 & 0.166 & 46 & 0.251 \\
\bottomrule
\end{tabular}}
\end{table}

ARISE-GS stays ahead of every baseline on both weaker inputs (Table~\ref{tab:supp-input-robust}). With a quarter of the Gaussians and the voxel size and evaluator thresholds of Sec.~\ref{sec:supp-evaluator} unchanged, it recovers 338 correct joints against 344 with the standard assets and keeps its joint accuracy (0.594 against 0.591), while part mIoU and full-open gIoU decrease to 0.606 and 0.447. With one tenth of the views, the mean PSNR falls by 4.4\,dB and correct joints decrease from 344 to 315. Reconstruction quality therefore affects recovery, but ARISE-GS keeps a clear lead: in both settings it exceeds every baseline in part mIoU, joint accuracy, correct joints, and full-open gIoU, although the baselines take ground-truth meshes or rendered views. The strongest of them, Particulate on original meshes, recovers 126 correct joints on this subset, against 315 for ARISE-GS with 12 training views.

\begin{figure}[t]
\centering
\includegraphics[width=\linewidth]{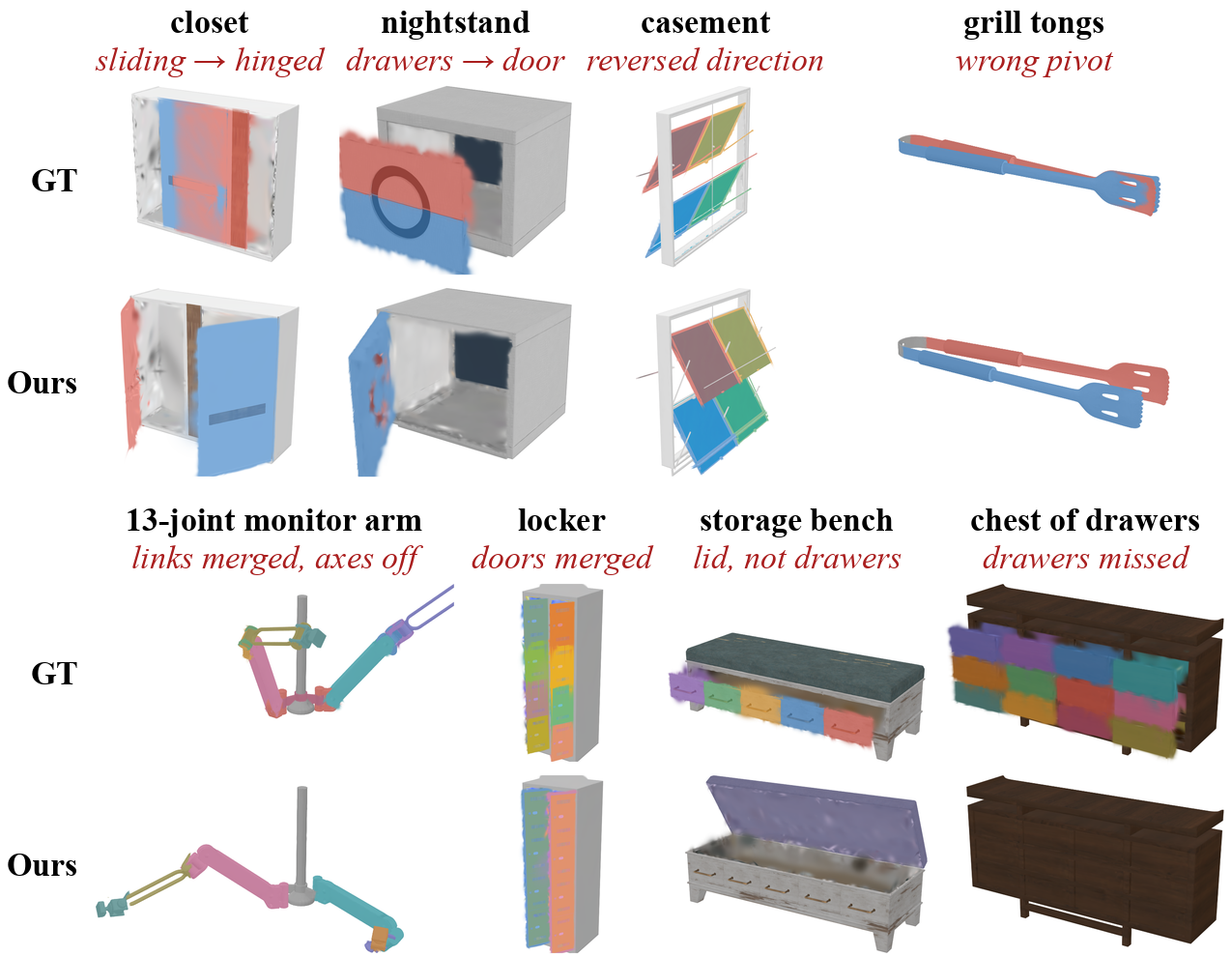}
\caption{Failure cases of ARISE-GS. Top: competing joint hypotheses. Bottom: interacting and occluded parts.}
\label{fig:supp-fail}
\end{figure}

\begin{figure*}[t]
\centering
\includegraphics[width=\textwidth]{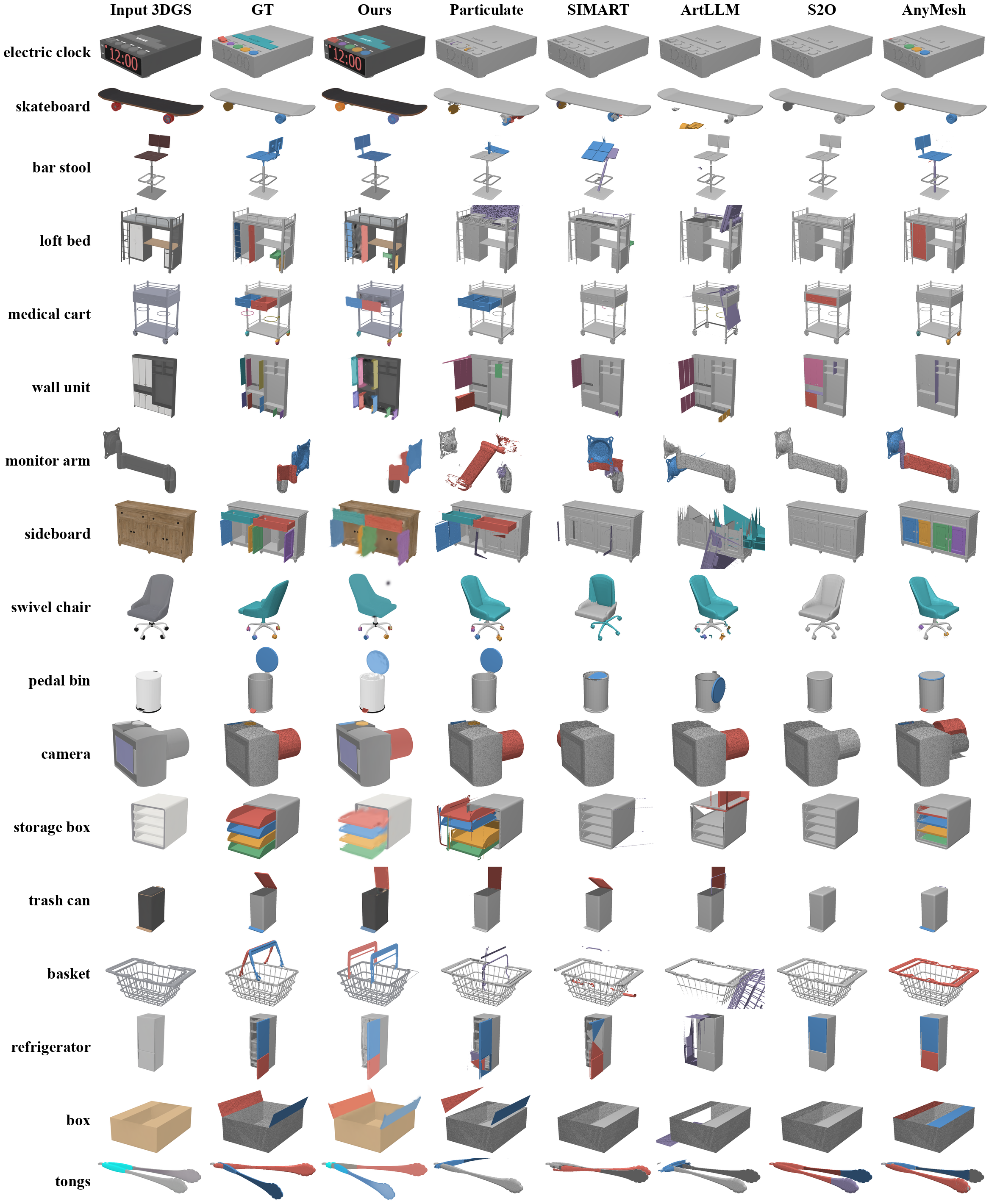}
\caption{Articulation recovery on seventeen benchmark objects, one per row. The first two columns show the closed input and the ground-truth open configuration. The remaining columns show ARISE-GS (Ours), Particulate, SIMART, ArtLLM, S2O and Articulate AnyMesh (AnyMesh). Colors distinguish movable parts within each output. On the basket handles and bin lids, ARISE-GS recovers the ground-truth axes and opening directions.}
\label{fig:supp-qual}
\end{figure*}

\subsection{Failure Cases}
Figure~\ref{fig:supp-fail} shows eight objects on which ARISE-GS recovers few correct joints, under the single-state ambiguities of Sec.~\ref{sec:conclusion}. \emph{Competing joint hypotheses:} a closed front admits several motions, so sliding parts can become hinged (closet, nightstand), and a hinge can open in reverse or turn about a wrong pivot (casement, grill tongs). \emph{Interacting parts:} the short links of the 13-joint monitor arm merge with longer ones, leaving several axes wrong. \emph{Occlusion:} doors and drawers with no visible seam are merged or missed (locker, storage bench, chest of drawers).

\subsection{Additional Qualitative Results}
Figure~\ref{fig:supp-qual} shows seventeen additional objects from ARISE-GS-500, comparing ARISE-GS with five baselines. They include repeated small parts (the casters of the medical cart and the swivel chair), a chain of joints (the wall-mounted monitor arm), and household motions: the lid of the pedal bin, the drawers of the storage box, and the basket handles.

\end{document}